\documentclass{huawei}

\usepackage{amssymb} 

\usepackage[T1]{fontenc}
\usepackage{newpxtext,newpxmath}
\usepackage{microtype}
\usepackage{setspace}
\usepackage{xcolor}
\usepackage{makecell}

\usepackage[most]{tcolorbox}
\usepackage[table]{xcolor}

\usepackage{xeCJK}

\usepackage{booktabs}
\usepackage{makecell}
\usepackage{graphicx}
\usepackage[table]{xcolor}

\definecolor{GroupBg}{HTML}{EDEFF2}
\definecolor{GroupText}{HTML}{374151}
\definecolor{OursBg}{HTML}{FCE8E6}
\definecolor{OursText}{HTML}{B42318}

\definecolor{deepblue}{RGB}{37,99,235}
\definecolor{lightblue}{RGB}{239,246,255}
\definecolor{lightgray}{RGB}{240,240,240}
\definecolor{lightred}{RGB}{255,230,230}

\usepackage[utf8]{inputenc} %
\usepackage[T1]{fontenc}    %
\usepackage{hyperref}       %
\usepackage{url}            %
\usepackage{booktabs}       %
\usepackage{amsfonts}       %
\usepackage{nicefrac}       %
\usepackage{microtype}      %
\usepackage{fancyhdr}  %
\usepackage{graphicx}
\usepackage{soul}

\usepackage{multirow}
\usepackage{multicol}
\usepackage{makecell}

\usepackage{enumitem}
\usepackage{xcolor}
\usepackage{longtable}
\usepackage{arydshln}

\usepackage{graphicx}
\usepackage{fancyhdr}
\usepackage{xcolor}
\usepackage{colortbl}
\usepackage{wrapfig}

\usepackage{etoc}
\usepackage{tabularx}
\usepackage{array}
\usepackage{xurl}

\usepackage[bottom]{footmisc}

\DeclareMicrotypeSet[protrusion]{onesearchbody}{encoding={TU},family={rm*}}

\titleformat{\paragraph}[runin]
  {\normalsize\sffamily\bfseries\upshape\color{ReportBlack}}
  {}
  {0pt}
  {}
\titlespacing*{\paragraph}{0pt}{7pt}{0.6em}

\titleformat*{\section}{%
  \sectionfont\sffamily\bfseries\color{TitleRed}%
}

\titleformat*{\subsection}{%
  \subsectionfont\sffamily\bfseries\color{TitleRed}%
}

\titleformat*{\subsubsection}{%
  \normalsize\sffamily\bfseries\color{TitleRed}%
}

\DeclareTextFontCommand{\textbf}{\bfseries\sffamily}

\patchcmd{\makehuaweiheader}
  {\reporttitlefont\rmfamily}
  {\reporttitlefont\sffamily}
  {}
  {\PackageWarning{titlefont}{Title font patch failed}}

\RequirePackage{caption}
\DeclareCaptionLabelSeparator{custom}{}
\DeclareCaptionFormat{custom}{{\sffamily\textbf{#1 #2}} #3}
\begin{document}

\title{
MMSearchArt: Training Unified Multimodal Deep Research Agents with Scalable Synthetic Task Mixtures
}

\author{
Huawei Cloud Post-Training Team\footnote{We welcome discussion, collaboration, and contributions to MMSearchArt: yuxh97@gmail.com, chenchong55@huawei.com}
}

\abstract{
Multimodal deep research agents extend internal knowledge with diverse external information sources. Their effectiveness depends on three core capabilities:\textbf{ visual grounding, cross-modal evidence seeking, and evidence organization and presentation.} These capabilities underpin a broad spectrum of tasks, from targeted visual question answering to open-ended research. 
However, existing systems predominantly focus on task-specific optimization and predefined workflows, limiting their adaptability across tasks and environments.
We present \textbf{MMSearchArt}, a unified multimodal deep research agent that develops these generalizable research capabilities to address heterogeneous information needs and satisfy task-specific requirements.
To this end, we develop a vision-in-the-loop data synthesis framework that generates both visually objective answering and open-ended research tasks spanning diverse cross-modal reasoning patterns. 
We synthesize long-horizon tasks through dependency-aware compositional visual reasoning and employ environment-first synthesis to generate research tasks and rubrics from topic-specific workspaces.
We further develop an effective post-training recipe integrating trajectory synthesis and quality assessment, mixed-task supervised fine-tuning, and mixed-task reinforcement learning across multiple harnesses.
The reinforcement learning stages incorporate both rubrics based pointwise and pairwise reward signals to provide complementary feedback for policy optimization. 
Extensive evaluation on multimodal question-answering and open-ended research benchmarks demonstrates that MMSearchArt achieves state-of-the-art performance among frontier post-trained models and outperforms closed-source baselines.
}

\maketitle

\vspace{-10mm}

\begin{figure}
    \centering
    \includegraphics[width=1.0\linewidth]{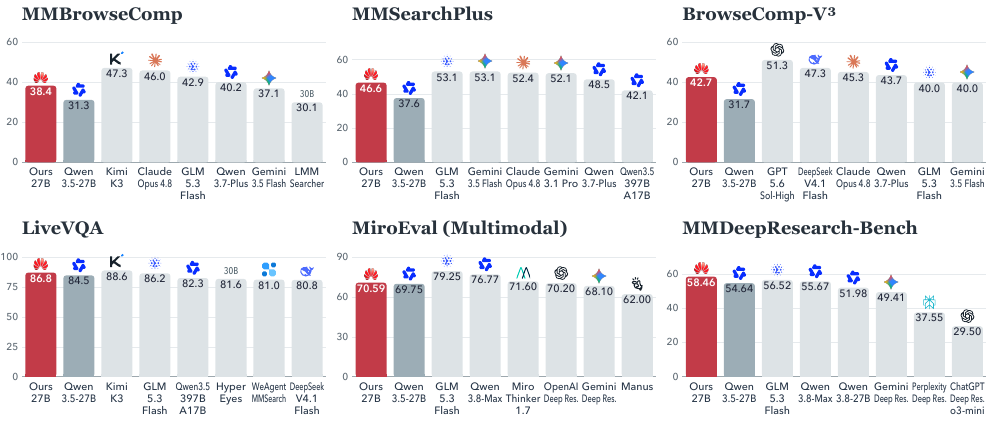}
\end{figure}

\renewcommand{\thefootnote}{\arabic{footnote}}

\section{Introduction}
\label{sec:introduction}
Multimodal deep research agents extend vision-language models beyond their internal knowledge by using tools to acquire and integrate information from diverse external sources, enabling them to tackle complex tasks in workplace and research settings \cite{chu2026redsearcher,huang2026visiondeepresearchincentivizingdeepresearchcapability,wu2025mmsearchr1incentivizinglmmssearch,chen2026opensearchvlopenrecipefrontier,liu2026weagentmmsearchnativetextvisioninteraction}. These real-world tasks range from identifying partially occluded entities in photographs to conducting domain-specific surveys and presenting findings through structured tables and diagrams.
Although their inputs, objectives, and output requirements vary, these tasks rely on three core capabilities:
\textbf{(1) Visual grounding:} interpreting complex visual content, including multi-objects, text-rich layouts, resolving entities and regions despite occlusion, distortion, and ambiguity.
\textbf{(2) Cross-modal evidence seeking:} retrieving, comparing, and verifying visual and textual evidence through long-horizon search and cross-modal reasoning.
\textbf{(3) Evidence organization and presentation:} synthesizing collected evidence into faithful answers or reports, with findings organized in specified formats such as structured tables and diagrams.

Recent efforts to build multimodal deep research agents, however, primarily focus on a narrow range of synthesized tasks, solvable through fixed reasoning chains \cite{wu2025mmsearchr1incentivizinglmmssearch,chu2026redsearcher,huang2026vision,chen2026opensearchvlopenrecipefrontier,zhang2026visual}, or relied on predefined workflows for information retrieval and report generation \cite{ye2026deepreporterdeepresearchgrounded,yang2025multimodaldeepresearchergeneratingtextchart,huang2026mmdeepresearchbenchbenchmarkmultimodaldeep}.
For example, some data construction pipelines begin with readily recognizable images, introduce intermediate visual dependencies into multi-hop search, and produce tasks with short, well-defined answers \cite{chu2026redsearcher,zhang2026visual}. Yet, increasing  trajectories length and frequency of modality alternation do not ensure that visual observations are necessary for subsequent evidence acquisition or that solving the task requires deeper cross-modal reasoning. Workflow-based systems, meanwhile, often depend on highly customized, scenario-specific harnesses with limited adaptability to new settings.
Therefore, a central challenge is to develop a unified training framework that teaches agents to coordinate these capabilities across diverse cross-modal reasoning patterns, supporting generalization to complex real-world research tasks.

To address this challenge, we introduce \textbf{MMSearchArt}, a unified multimodal deep research agent developed through scalable synthetic task generation and multi-stage post-training. Our approach centers on a \textbf{vision-in-the-loop} synthesis framework that constructs two complementary task families: objective tasks with verifiable answers and open-ended research tasks. For objective tasks, we propose a \textbf{Dependency-Aware Compositional Visual Reasoning} pipeline that constructs challenging, long-horizon tasks spanning diverse multimodal reasoning patterns. These tasks make subsequent evidence acquisition dependent on intermediate visual findings and require agents to integrate visual and textual evidence to derive the final answer. For open-ended tasks, we adopt an environment-first strategy that constructs workspaces populated with topic-relevant files, then generates execution-grounded tasks with accompanying evaluation rubrics. Our training recipe integrates trajectory synthesis and quality assessment, mixed-task supervised fine-tuning, and mixed-task reinforcement learning across multiple harnesses. We tailor reward functions to each task and combine rubric-based pointwise scores with pairwise preferences to provide complementary feedback for policy optimization.

Built on Qwen3.5-27B \cite{qwen2026}, we evaluate MMSearchArt on thirteen benchmarks spanning multimodal question answering and open-ended research. MMSearchArt improves performance on all ten objective question-answering benchmarks, raising the average score from 52.61 to 58.28. In particular, it achieves scores of 42.7 on BrowseComp-V$^3$ and 38.4 on MMBrowseComp, corresponding to relative improvements of 34.70\% and 22.68\%, respectively. Furthermore, on our CruxSearch benchmark \cite{sun2026cruxsearchbenchmarkingreasoningintensivemultimodal}, MMSearchArt substantially boosts performance from 16.1 to 25.6, yielding a 59\% relative surge. These gains extend to open-ended research, with improvements of 3.82 points on MMDeepResearch and 3.80 points on TVIR. Extensive experiments across these benchmarks demonstrate that our agent achieves the state-of-the-art performance, significantly outperforming existing open-source and proprietary models. Our main contributions are summarized as follows: 

\begin{itemize}
    \item \textbf{A scalable vision-in-the-loop task synthesis framework.} The dependency-aware pipeline constructs objective tasks in which intermediate visual findings are necessary for subsequent evidence acquisition, and the environment-first pipeline generates research tasks from topic-specific workspaces.
    \item \textbf{Unified post-training across tasks and harnesses.} We develop an effective multi-stage training recipe that combines trajectory synthesis and quality assessment, mixed-task supervised fine-tuning, and mixed-task reinforcement learning across multiple harnesses.
    \item \textbf{Empirical findings.} Across 13 benchmarks, MMSearchArt-27B achieves average relative improvements of 17.6\% on visual question answering and 4.6\% on open-ended research tasks, advancing the open-source frontier in multimodal deep search and deep research.
\end{itemize}

\begin{figure*}[t]
    \centering
    \includegraphics[width=\textwidth]{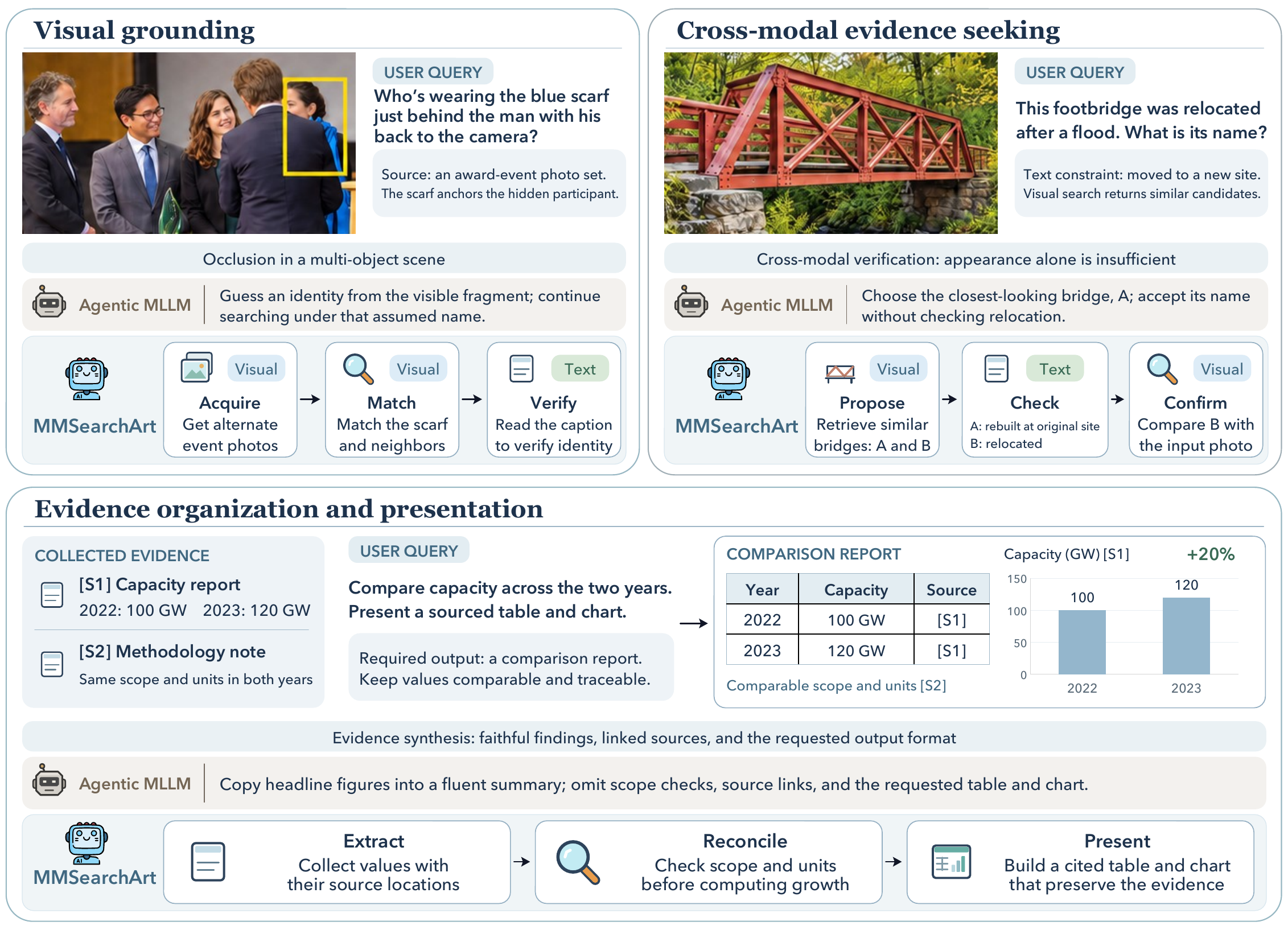}
    \caption{
        Three examples of multimodal research with MMSearchArt.
        In the top-left panel, the agent uses event photos and a caption to identify a partly hidden participant.
        In the top-right panel, it uses relocation history to distinguish visually similar footbridges.
        In the bottom panel, it presents a capacity comparison in a table and chart with source citations.
        Each panel also shows the baseline agent's approach.
    }
    \label{fig:visual_evidence}
\end{figure*}

\section{Multimodal-conditioned Synthesis Task}
\label{sec:dataset-curation}
To equip the model with robust reasoning and tool-use capabilities for complex information-seeking tasks, we develop two scalable data synthesis pipelines for visually grounded objective task and open-ended research, respectively. The objective-task pipeline composes image-grounded references and cross-modal evidence into visual question answering (VQA), while the open-ended pipeline generates research assignments with explicit evidence organization and presentation. 

\subsection{Visually Grounded Objective Task Synthesis}
\label{sec:objective-task-synthesis}
\begin{figure}[h]
    \centering
    \includegraphics[width=\linewidth]{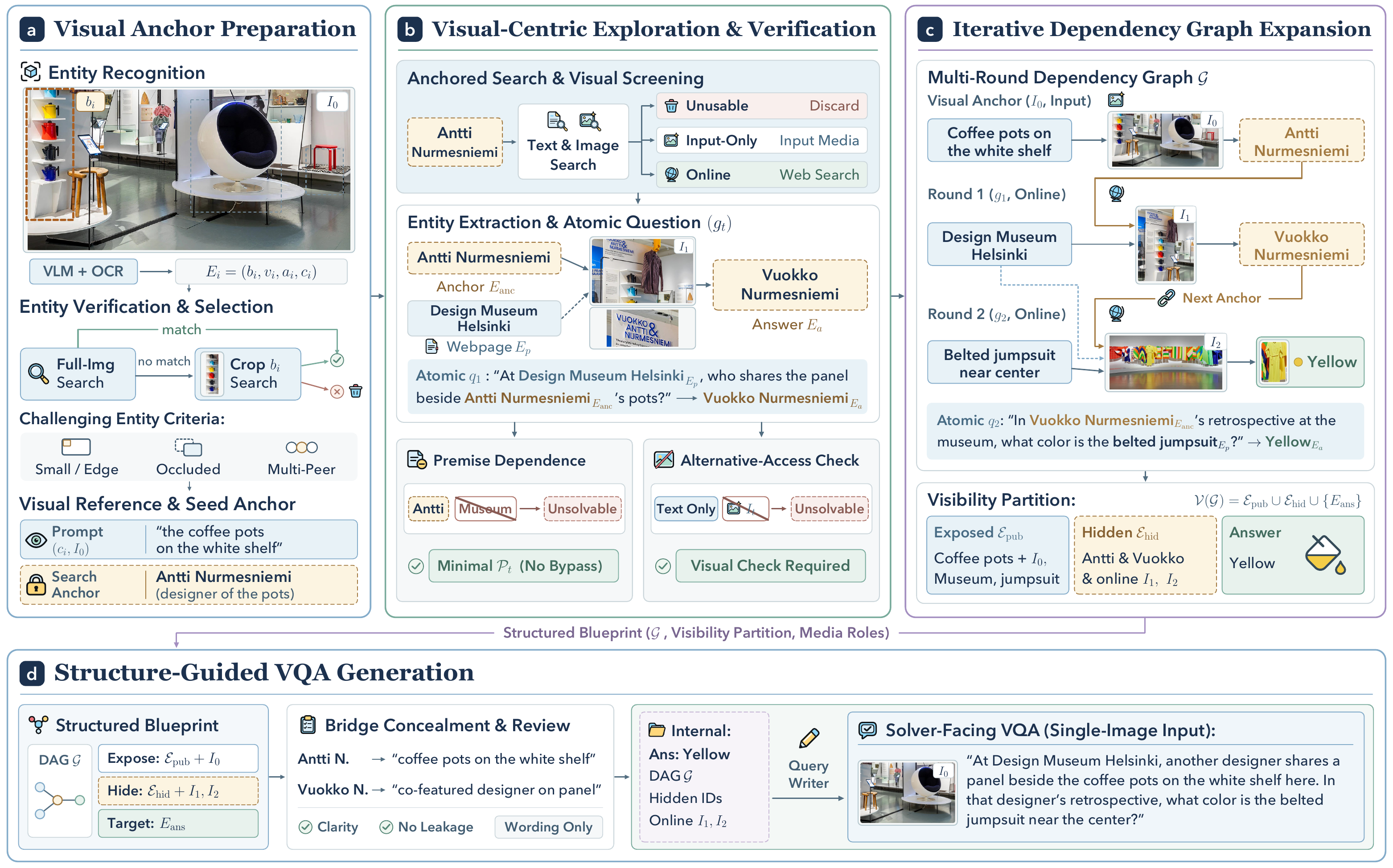}
    \caption{\textbf{Visually grounded objective task synthesis.} Starting from verified visual anchors, the pipeline iteratively builds and checks image-centered atomic subgraphs across rounds to form an acyclic dependency graph. The resulting graph separates exposed premises from concealed bridge entities, guiding the query writer to generate natural, shortcut-resistant VQA tasks.}
    \label{fig:objective-synthesis}
\end{figure}

In order to construct high-quality training data for multimodal deep search agent, we propose a \emph{Dependency-Aware Compositional Visual Reasoning} pipeline for visually grounded objective task. As illustrated in Figure~\ref{fig:objective-synthesis}, the construction proceeds through four stages: visual anchor preparation, visual-centric exploration and verification, iterative dependency graph expansion, and VQA generation. Our pipeline produces multi-hop visual-grounded questions with verifiable reference answers for subsequent
training without manual annotation. Starting from complex visual-centric anchor, we construct tasks in which intermediate visual findings serve as necessary premises for subsequent reasoning
steps and complementary evidence jointly determines the final answer.

\subsubsection{Visual Anchor Preparation}
\label{sec:objective-grounding}
We prepare visual anchors that require fine-grained visual grounding while providing sufficient evidence to verify the intended target. Instead of relying solely on single-subject images with limited visual context, we collect social media photographs, online video frames, and film stills as source images, prioritizing scenes with multiple entities, partial occlusion, or targets near image boundaries. These conditions motivate close visual inspection and external evidence acquisition to distinguish plausible candidates. To turn such complex scenes into reliable visual reasoning at any step, we design a four-stage pipeline: entity recognition, verification and filtering, challenging entity selection, and visual reference construction.

\paragraph{Entity Recognition.}
Each candidate image first undergoes quality and searchability screening to exclude low-resolution frames, corrupted files, and generic scenes that lack specific identifiable entities, such as featureless landscapes or anonymous crowds. For each retained image, a vision-language model (VLM) analyzes the visual content without access to the original post caption, preventing the direct transfer of caption-provided names into its description. The VLM detects candidate entities, generates fine-grained visual tags, and performs optical character recognition (OCR) to transcribe visible scene text, including jersey numbers, storefront signs, badges, and packaging labels. The output is a structured inventory in which each candidate entity $E_i$ is represented as:
\begin{equation}
  E_i = (b_i, v_i, a_i, c_i),
  \label{eq:anchor}
\end{equation}
where $b_i$ denotes the normalized bounding box, $v_i \in \{\text{full}, \text{partial}, \text{occluded}\}$ records the visibility state, $a_i$ is a concise description of observable attributes such as clothing, posture, and relative spatial position, and $c_i$ is the candidate entity identity proposed by the VLM from pixel cues and its OCR transcriptions.

\paragraph{Entity Verification and Filtering.}
Not all detected candidates are suitable as search anchors. We apply a two-step filtering procedure to ensure visual anchor quality:
\textit{(1) Two-Pass Reverse Image Search Verification.}
For each candidate entity, we first perform reverse image search on the full image and check whether the entity is mentioned in the image caption. If no match is found, we crop the image to the region specified by $b_i$ and repeat reverse image search, applying the same caption-based matching criterion. Entities that remain unconfirmed after both passes are discarded.
\textit{(2) Artifact and Generic Mention Filtering.}
We next remove media artifacts, including watermarks and broadcast logos. Generic categories without specific identifiers or supporting OCR evidence are retained only as auxiliary context, while verified named entities are retained as eligible candidates for further target selection.

\paragraph{Challenging Entity Selection.}
We select challenging targets from the verified entity inventory by considering the image regions specified by their bounding boxes, supporting evidence retrieved during reverse image search (e.g., webpage titles and document), and OCR text extracted from the image. Selection covers three settings designed to support fine-grained visual inspection and compositional reasoning:

\textit{Targets with Limited Visual Cues.}
We prioritize targets with incomplete visual context, along with small or peripheral entities, partially occluded subjects, and slightly blurred background figures, which encourages close inspection of subtle local details and surrounding visual context to identify discriminative features and establish their identities.

\textit{Targets Requiring Intra-Image Disambiguation.}
When an image contains multiple entities of the same coarse category, we select targets with plausible alternatives in the scene. The resulting references require distinguishing among these candidates either through fine-grained visual cues (such as attire, gestures, or relative position) or through retrieved evidence establishing which candidate satisfies a factual constraint stated in the query.

\textit{Targets Requiring Compositional Reasoning.}
Beyond individual targets, we select multiple verified entities within the same frame to construct relational queries. When a record contains multiple images, we establish correspondences to a shared entity through cross-view matching or complementary evidence aggregation, enabling questions that require compositional reasoning across images.

\paragraph{Visual Reference Construction and Search Anchors.}
We construct natural-language references specifically for the selected challenging entities based on observable attributes, spatial relations, or evidence-dependent conditions, and incorporate them into the final question. These references exclude identity-revealing proper nouns, brand names, and aliases, while retaining sufficient information to uniquely identify the target through visual inspection and external evidence. In addition, we introduce \emph{search anchors} to guide subsequent evidence retrieval, where each anchor is either a challenging entity itself or an associated entity elicited from a query about it. Depending on how visual inputs are provided in the initial query, we instantiate three VQA settings:

\begin{itemize}[leftmargin=1.5em, topsep=3pt, itemsep=3pt]
    \item \textbf{Single-Image VQA.}
    A single input image contains one or more target entities. References identify targets through spatial position (e.g., ``the second person from the left in the back row''), discriminative visual attributes (e.g., ``the man in the dark suit raising his hand''), or relations to recognizable neighbors when the target is partially occluded (e.g., ``the person partially hidden behind the man in the blue shirt''). Questions may also link multiple verified entities through shared facts, requiring their evidence to be considered jointly.

    \item \textbf{Multi-Image VQA.}
    Multiple input images provide complementary observations for cross-image reasoning. Images depicting the same entity support identity verification across viewpoints, while images depicting distinct entities support comparisons or relational questions that integrate evidence from each image. Each designated image contributes to target resolution or final answer determination.

    \item \textbf{No-Image VQA (Text-Only Input).}
    The initial query contains only text, with descriptive clues specifying the visual evidence to seek (e.g., "the poster of the science fiction movie released in late 2000s"). The agent uses these clues and intermediate findings to retrieve and inspect relevant images online, incorporating visual observations into target identification, subsequent reasoning, or the final answer.
\end{itemize}

\subsubsection{Visual-Centric Exploration and Verification}
\label{sec:objective-evidence-acquisition}
After grounding a challenging visual anchor in a complex input image, the pipeline enters an iterative graph construction loop that transforms raw web images and webpages into validated, image-centric reasoning steps. Merely attaching retrieved images to a question neither ensures genuine visual inspection nor prevents an agent from bypassing intermediate clues via text-only shortcuts. To enforce visual necessity, each iteration $t$ proceeds from an active search anchor entity $E_{\text{anc}}^{(t)}$ through three sequential stages: visual screening, anchor-linked subgraph construction, and dependency verification. Specifically, $E_{\text{anc}}^{(0)}$ is initialized as the search anchor—such as the designer \textit{Antti Nurmesniemi} identified from the coffee pots in Figure~\ref{fig:objective-synthesis}(a)—while the related visual clue $a_i$ and the original image $I_0$ are reserved for final question formulation.

\paragraph{Anchored Multimodal Search and Visual Screening.}
To ensure that every candidate image added to the graph is both informative and usable by a search agent, we screen all images retrieved for the active anchor before extracting any facts. Starting from $E_{\text{anc}}^{(t)}$, we perform interleaved web and image searches to gather candidate images along with their surrounding webpage context. However, raw search results vary widely in both visual quality and open-web retrievability: some images lack clear, verifiable visual details, while others cannot be reliably retrieved online using short, natural descriptions without leaking the answer. We therefore categorize the retrieved images into three types:

\begin{itemize}[leftmargin=1.5em, topsep=3pt, itemsep=3pt]
    \item \textbf{Unusable images:} Low-resolution, generic, or uninformative visuals that cannot support a clear, checkable visual question. These images are discarded immediately.
    \item \textbf{Input-only images:} Informative images that an agent cannot reliably find online using short, natural descriptions without revealing hidden answers. These images are restricted to serving as input images provided directly alongside the question.
    \item \textbf{Online-retrievable images:} Informative images containing clear visual details that an agent can realistically search for and find on the web from earlier clues. These images serve as visual evidence that the agent must retrieve and inspect during problem solving.
\end{itemize}
By discarding unusable visuals and separating input-only from online-retrievable images up front, this screening step assigns every retained image a clear and realistic role in subsequent task construction and agent-based solving.

\paragraph{Anchored Entity Extraction and Atomic Subgraph Construction.}
For each retained input-only or online-retrievable image $I_t$, we next turn its visual content into a single-step question centered on $I_t$ and linked to the current anchor, so that it can be chained across rounds. We begin by extracting a set of key entities associated with $I_t$. An extracted entity need not appear directly in the image pixels; it may also connect to $I_t$ through a single direct textual link on the accompanying webpage, such as a brand, event, or venue mentioned beside the photograph. To keep the reasoning chain connected across rounds, this entity set must include the current anchor $E_{\text{anc}}^{(t)}$. Using these entities, we formulate an image-centric atomic question $q_t$ that treats one or more \emph{premise entities} $\mathcal{P}_t = \{E_{p_1}, \dots, E_{p_k}\}$ as known clues to ask for a single \emph{answer entity} $E_a^{(t)} \notin \mathcal{P}_t$. This step forms a local question subgraph:
\begin{equation}
  g_t = \Bigl(\mathcal{P}_t \xrightarrow{\;I_t,\, q_t\;} E_a^{(t)}\Bigr),
  \qquad \mathcal{P}_t = \{E_{p_1}, \dots, E_{p_k}\}, \quad E_{\text{anc}}^{(t)} \in \mathcal{P}_t \cup \{E_a^{(t)}\}.
  \label{eq:atomic-subgraph}
\end{equation}
In this subgraph, the key visual fact needed to move from $\mathcal{P}_t$ to $E_a^{(t)}$ must be observed in $I_t$, and whether $I_t$ is input-only or online-retrievable is recorded alongside $g_t$. Each retained image thus yields a clear, anchor-linked single-step subgraph ready for strict verification.

\paragraph{Premise Dependence and Alternative-Access Verification.}
Even when an atomic subgraph $g_t$ is factually supported by $I_t$, extra clues or text-only shortcuts may still allow an agent to answer $q_t$ without utilizing all premises or inspecting $I_t$. Before admitting $g_t$ into the reasoning graph, we therefore apply two complementary verification checks:
\begin{itemize}[leftmargin=1.5em, topsep=3pt, itemsep=3pt]
    \item \textbf{Premise Dependence.}
    We verify that $\mathcal{P}_t$ constitutes a minimal premise set free of redundant entities. Specifically, removing any single premise $E_p \in \mathcal{P}_t$ alongside its identifying clues must render $E_a^{(t)}$ uniquely indeterminable, even with $I_t$ provided. This minimality constraint ensures that every premise is indispensable, preventing agents from bypassing required reasoning steps when entities are later chained or hidden.

    \item \textbf{Alternative-Access Verification.}
    Even under minimal premises, a visual fact in $I_t$ might still be recoverable via text search or parametric knowledge alone, enabling agents to circumvent visual inspection. To rule out such shortcuts, we withhold $I_t$ while retaining $\mathcal{P}_t$, testing whether text-only search or direct model recall can still recover $E_a^{(t)}$; any question resolved without $I_t$ is subsequently downgraded or discarded.
\end{itemize}
Collectively, visual screening, subgraph construction, and these verification checks ensure that each retained subgraph $g_t$ is non-redundant, strictly dependent on $I_t$, and cleanly anchored to $E_{\text{anc}}^{(t)}$, providing reliable building blocks for multi-round graph expansion.

\subsubsection{Iterative Dependency Graph Expansion}
\label{sec:objective-composition}
A single verified subgraph $g_t$ captures only one validated reasoning step grounded in a single image, whereas multi-step multimodal search requires chaining and synthesizing discoveries across multiple visual sources. By iteratively applying the single-round procedure of Section~\ref{sec:objective-evidence-acquisition} to newly discovered entities, local subgraphs assemble into a global dependency graph whose structure reveals both the multi-hop reasoning path and which clues should be exposed in the initial question or withheld for the agent to uncover.

\paragraph{Multi-Round Graph Expansion.}
To grow a local atomic subgraph into a multi-hop reasoning graph, we iteratively select non-anchor entities within the subgraph that can lead to new visual evidence to seed subsequent rounds. Once round $t$ yields a verified subgraph $g_t$ containing $E_{\text{anc}}^{(t)}$, we select one or more candidate entities from the remaining set $(\mathcal{P}_t \cup \{E_a^{(t)}\}) \setminus \{E_{\text{anc}}^{(t)}\}$ as anchors for round $t{+}1$. Each chosen anchor triggers a new search, screening, extraction, and verification cycle that appends another image-centric subgraph via the shared entity. For example, in Figure~\ref{fig:objective-synthesis}(a)--(c), grounding the colorful coffee pots in input photo $I_0$ yields \textit{Antti Nurmesniemi} to seed Round~1, whose exhibition photograph $I_1$ at Design Museum Helsinki reveals the co-featured designer \textit{Vuokko Nurmesniemi}. Selecting \textit{Vuokko Nurmesniemi} as the anchor for Round~2 retrieves her retrospective exhibition view $I_2$ at the same museum to determine the color of the belted jumpsuit. Depending on the expansion strategy, selecting a single entity per round constructs a \emph{serial multi-hop chain}. Conversely, expanding multiple entities—or merging explorations initiated from distinct anchors—yields \emph{branching and merging graphs} in which multiple independent findings converge to determine a downstream answer. Through this iterative process, diverse cross-modal reasoning structures emerge naturally without relying on rigid, hand-crafted templates.

\paragraph{Global Dependency Graph.}
Upon termination, merging the retained atomic subgraphs across their shared anchor entities yields a global directed dependency graph $\mathcal{G}$. Co-referent mentions of the same entity across rounds are consolidated into a single node, and optional text-based connecting steps may also be incorporated, provided they satisfy the same premise-dependence checks. To ensure that $\mathcal{G}$ represents a well-formed, solvable task rather than a disjointed collection of web facts, we enforce three global constraints. First, $\mathcal{G}$ must form a directed acyclic graph (DAG) with a unique terminal answer entity $E_{\text{ans}}$ reachable from every retained subgraph. Second, every entity absent from the initial query must be uniquely derived from a single preceding subgraph. Third, every online-retrievable image must be locatable solely from initial clues or previously discovered entities, thereby preventing circular dependencies in which retrieving an image requires information visible only within that image itself. Together, these constraints guarantee that every subgraph contributes to a coherent, step-by-step reasoning trajectory culminating uniquely in $E_{\text{ans}}$.

\paragraph{Visibility Partition of Entities.}
A key advantage of constructing $\mathcal{G}$ from verified atomic subgraphs is that its topology naturally dictates which information should be exposed to the agent and which must be withheld for active discovery. Specifically, $\mathcal{G}$ partitions its entity set $\mathcal{V}(\mathcal{G})$ into three disjoint subsets:
\begin{equation}
  \mathcal{V}(\mathcal{G}) = \mathcal{E}_{\text{pub}} \cup \mathcal{E}_{\text{hid}} \cup \{E_{\text{ans}}\}.
  \label{eq:visibility-partition}
\end{equation}
\begin{itemize}[leftmargin=1.5em, topsep=3pt, itemsep=3pt]
    \item \textbf{Exposed Starting Premises ($\mathcal{E}_{\text{pub}}$):} This subset comprises root entities not derived from any preceding subgraph in $\mathcal{G}$, paired with any associated input-only images. For an initial visual anchor $E_i=(b_i, v_i, a_i, c_i)$ from Section~\ref{sec:objective-grounding}, only a non-identifying visual description—such as its observable attributes $a_i$ in the provided image—is included in $\mathcal{E}_{\text{pub}}$, while its verified identity $c_i$ remains concealed in $\mathcal{E}_{\text{hid}}$. Because every atomic premise set is minimal, exposing $\mathcal{E}_{\text{pub}}$ provides the minimal yet sufficient starting clues required for a unique solution.

    \item \textbf{Concealed Bridge Entities ($\mathcal{E}_{\text{hid}}$):} This subset consists of intermediate anchor entities that connect adjacent subgraphs by serving as the answer to one step and a premise for the next, such as \textit{Antti Nurmesniemi} and \textit{Vuokko Nurmesniemi} in Figure~\ref{fig:objective-synthesis}. Withholding $\mathcal{E}_{\text{hid}}$ and all online-retrievable images compels the agent to uncover these bridge entities by alternating between visual inspection and web search.

    \item \textbf{Final Answer ($E_{\text{ans}}$):} This terminal entity in $\mathcal{G}$ serves as the verifiable ground-truth answer.
\end{itemize}
Overall, multi-round expansion and step-by-step verification jointly establish both the complete multi-hop reasoning trajectory and the exact visibility partition of entities before any natural-language question is formulated.

\subsubsection{Structure-Guided VQA Generation}
\label{sec:objective-question-realization}
Directly instructing a language model to invent multi-hop visual questions often yields ambiguous references, broken reasoning chains, or leaked intermediate entities. With the verified dependency graph $\mathcal{G}$ and its visibility partition in place, our final stage casts VQA generation as formulating a natural-language question directly from this structured representation, followed by a targeted consistency check to ensure faithful realization.

\paragraph{Formulating the Question from the Structured Blueprint.}
To preserve every verified dependency when constructing the final question, we supply a dedicated query writer with the complete structured blueprint—comprising the dependency graph $\mathcal{G}$, atomic questions $\{q_m\}$, visibility partition $(\mathcal{E}_{\text{pub}}, \mathcal{E}_{\text{hid}}, E_{\text{ans}})$, and the availability type (input-only or online-retrievable) of each image. Traversing $\mathcal{G}$ from starting clues to the final answer, the query writer states each exposed premise in $\mathcal{E}_{\text{pub}}$ directly via its given clue or visual description, while concealing every bridge entity in $\mathcal{E}_{\text{hid}}$ by replacing its name with a reference to how it is resolved in the preceding step. In Figure~\ref{fig:objective-synthesis}(d), for example, neither \textit{Antti Nurmesniemi} nor \textit{Vuokko Nurmesniemi} is named; instead, they are expressed through ``the coffee pots on the white shelf here'' paired with input image $I_0$ and ``that designer's retrospective.'' Meanwhile, input-only images are provided directly alongside the question to yield Single-Image or Multi-Image VQA, whereas tasks whose visual evidence is entirely online-retrievable naturally form No-Image VQA. Online-retrievable images are referenced strictly through search clues from earlier steps that enable locating the image without leaking any hidden answer. Consequently, the resulting question faithfully reflects the multi-step reasoning trajectory without disclosing any intermediate entity or answer.

\paragraph{Consistency Review and Task Packaging.}
Because natural-language phrasing can still introduce ambiguous coreferences or inadvertent hints, each candidate question undergoes a final quality check prior to release. This check verifies that the question aligns with $\mathcal{G}$, that every phrase unambiguously resolves to its intended object or image, and that neither concealed bridge entities $\mathcal{E}_{\text{hid}}$ nor the final answer $E_{\text{ans}}$ is leaked. Whenever a defect is identified, only the phrasing is revised while $\mathcal{G}$ remains fixed. Finally, the pipeline outputs a clean task package that separates the \emph{agent-facing VQA}—consisting of the natural-language question and any associated input-only images—from the \emph{internal construction record}, which stores the ground-truth answer $E_{\text{ans}}$, dependency graph $\mathcal{G}$, concealed bridge entities, and online visual sources.

\begin{figure}[t]
    \centering
    \includegraphics[width=\linewidth]{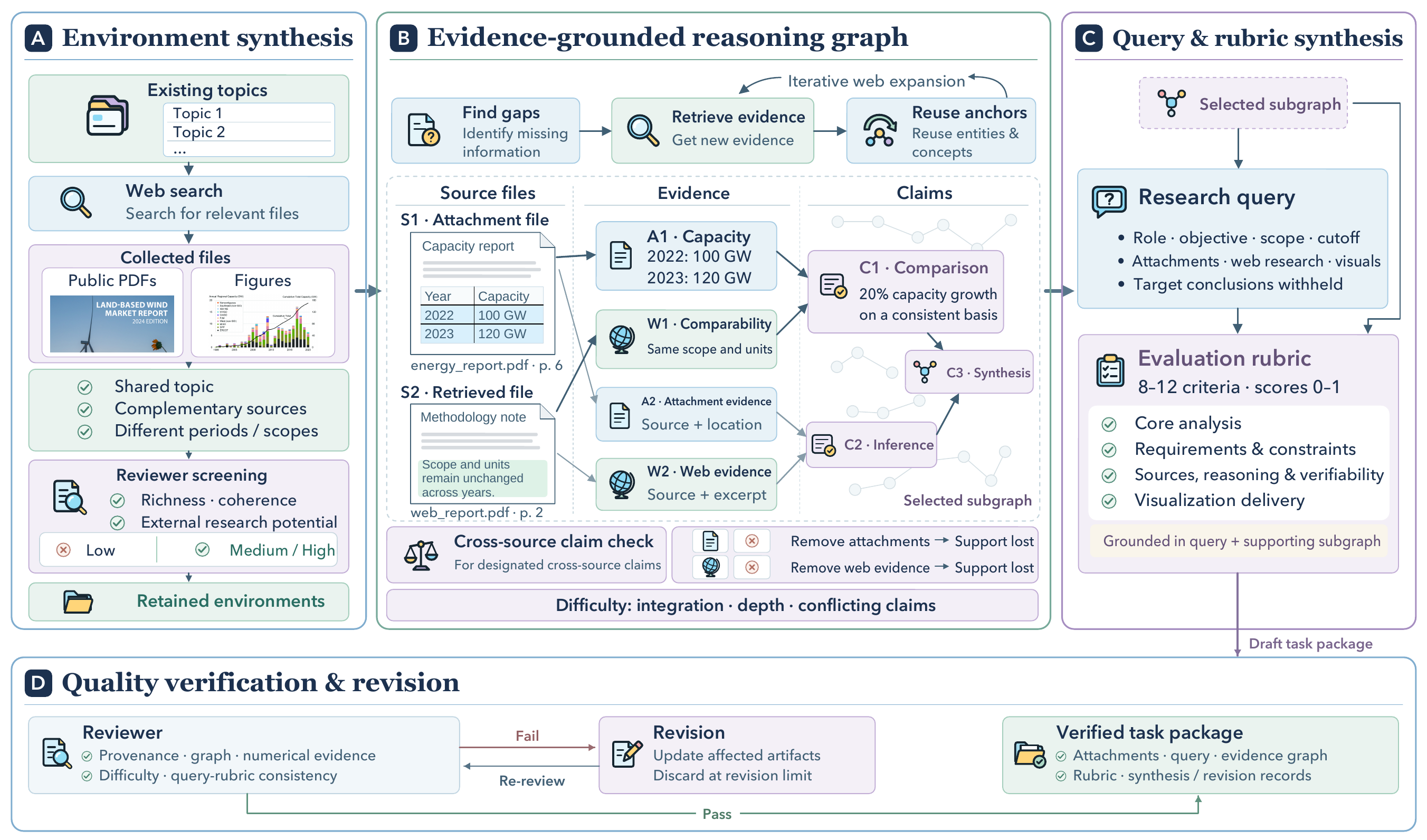}
    \caption{\textbf{Open-ended research task synthesis.}
Attachment and web evidence are integrated into evidence-grounded reasoning graphs to guide research query and evaluation rubric synthesis. Task packages are independently reviewed, revised as needed,
and retained only after passing verification.}
    \label{fig:research-task-synthesis}
\end{figure}

\subsection{Open-Ended Research Task Synthesis}
We adopt an environment-first strategy to synthesize open-ended research tasks that require agents to analyze heterogeneous documents, gather information from external sources, and produce substantive analytical reports supported by well-designed visualizations.
As illustrated in Figure \ref{fig:research-task-synthesis}, the pipeline first constructs workspaces populated with topic-relevant files, establishing a concrete evidence environment for task synthesis.
Within each workspace, we construct \textbf{evidence-grounded reasoning graphs} that connects evidence from multiple documents and external sources.
We then derive research tasks and accompanying evaluation rubrics from the sampled subgraphs, grounding task requirements and evaluation criteria in the evidence and reasoning paths available within the constructed environment.
This design supports the construction of tasks that require explicit multi-step reasoning and in-depth synthesis across diverse sources.

\paragraph{Environment Synthesis}
We begin by selecting a topic from a predefined topic pool and construct a research environment by gathering a coherent collection of publicly accessible web materials, such as PDFs and figures, related to that topic.
Within each collection, materials are linked through meaningful analytical relationships, such as differences in reporting periods or measurement scopes.
Heterogeneous materials, such as image--PDF pairs, are drawn from distinct sources and selected to provide complementary evidence.
A reviewer agent examines the original materials to assess the richness of task-relevant evidence, the coherence and complementarity of the collection, and opportunities for further external investigation beyond the provided materials. The reviewer then classifies each collection into three difficulty levels, reflecting the complexity of cross-source reasoning and evidence organization, and we discard collections assigned to the lowest level.

\paragraph{Research Task Synthesis}
To construct research tasks that require both document analysis and external information gathering, we build an evidence-grounded reasoning graph for each task environment and iteratively expand it through web retrieval. The graph contains evidence nodes and claim nodes, connected by explicit dependency edges. We initialize it by extracting atomic evidence from the provided materials, recording the source and precise location for traceability.
In each iteration, an expansion agent identifies missing information and conducts web searches to gather additional evidence. Entities and concepts discovered in earlier retrieval steps are retained alongside supporting excerpts and reused as anchors for subsequent queries, forming multi-hop retrieval chains. The agent then derives comparisons, inferences and analytical conclusions from attachment evidence, retrieval evidence or previously supported claims. Each conclusion is represented as a claim node with explicit links to its supporting parents, enabling both direct inference from evidence and higher-order synthesis across claims.
To qualify as a cross-source claim, a conclusion must require evidence from both the attachments and the web. We verify this requirement through a counterfactual check: we separately remove the evidence originating from each source category and assess whether the claim loses essential support in both cases. Graph expansion continues until the specified reasoning requirements are met or further retrieval yields no useful progress.

We then sample a connected subgraph comprising target claims and their supporting evidence, and formulate a research task that requires the reasoning captured by this subgraph. Task difficulty is governed by the selected claims and their dependency structure, including the extent of verified cross-source integration, the depth of reasoning dependencies, and the need to reconcile conflicting claims. These requirements become progressively more demanding across difficulty levels. Finally, we frame the task as a scenario that specifies a combination of the intended role, research objective, scope, and information cutoff date. The resulting query may explicitly require the use of attachments, external investigation, and relevant visualizations, while withholding the target conclusions. 

We expand up to three distinct evidence graphs for each environment and generate only one query from each resulting graph.

\paragraph{Rubrics Synthesis}
We generate a task-specific evaluation rubric from the synthesized query and its supporting evidence--claim subgraph.
Each rubric comprises eight to twelve independently assessable criteria, with two to three criteria covering each of four dimensions: task completion and core analysis, coverage of requirements and constraints, source quality, argumentation, and verifiability, and visualization delivery. Each criterion is scored on a scale from 0 to 1 and introduces no additional evidence or factual targets.

\paragraph{Quality Verification \& Revision}
An independent reviewer agent evaluates each task package for source provenance, graph integrity, numerical evidence, target-path difficulty, and query--rubric consistency. Packages that fail review are forwarded to a revision agent, together with the reviewer's feedback and all retained task artifacts and process records, including the source attachments, query, evidence graph, rubric, and synthesis and revision logs.
The revision agent addresses the identified issues and updates the affected components, after which the revised package is reviewed again. This review--revision cycle continues until the package passes verification or reaches a predefined revision limit. Only packages that pass verification are retained for downstream use.

\section{Training Recipe for MMSearchArt}
Building on our synthetic task mixture, we train \textbf{MMSearchArt} through a multi-stage post-training procedure, compromising trajectory synthesis, mixed-task supervised fine-tuning, and mixed-task reinforcement learning across multiple
harnesses. SFT establishes multi-turn cross-modal reasoning and tool-use behaviors, while RL refines and generalize these behaviors through task-specific feedback across multiple harnesses, supporting adaptation to diverse tasks.

\subsection{Trajectory Synthesis and Quality Assessment}
\label{sec:trajectory-synthesis-filtering}

Following the ReAct paradigm \cite{yao2022react}, we generate four multi-turn trajectories for each task using multiple teacher models. Each trajectory is executed in the corresponding task environment, preserving its tool configuration, files, and code execution workspace. The teacher model interleaves reasoning with tool use: it interprets the accumulated evidence, selects an appropriate action, and incorporates the resulting observations into subsequent decisions. We record the complete interaction history, including model outputs and tool responses, together with the files and intermediate artifacts produced in the local workspace. These records support subsequent quality assessment and SFT data construction.
To improve synthesis throughput and completion rates under high concurrency, we incorporate fault-tolerance mechanisms: 
1) Timeout control and bounded retries.
We enforce timeouts for model inference and tool execution to prevent stalled requests from indefinitely occupying resources. Transient failures, such as network interruptions and service rate limits, trigger a bounded number of retries with exponential backoff.
2) Checkpointing and failure recovery.
We periodically save the interaction history, tool execution status, and associated workspace state. Interrupted trajectories resume from the latest consistent checkpoint, reusing completed tool results and their corresponding artifacts. Trajectories that cannot be recovered within the retry budget are terminated and logged for diagnosis.

\begin{figure}[t]
    \centering
    \includegraphics[width=\linewidth]{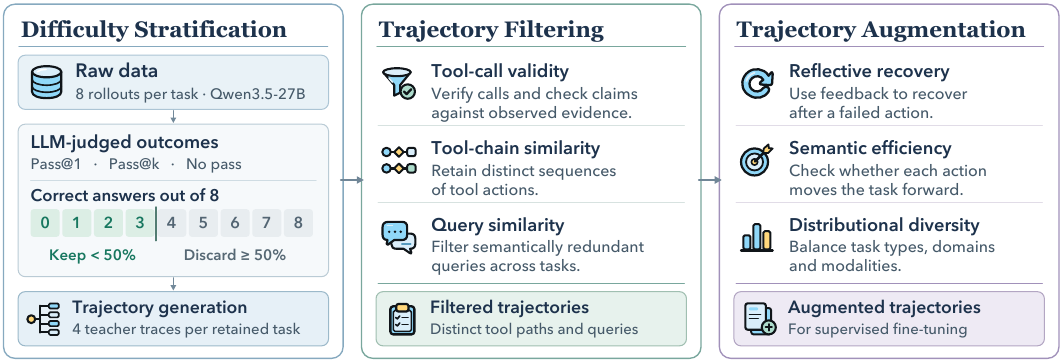}
    \caption{\textbf{Trajectory filtering pipeline for visually grounded objective and open-ended research tasks.}}
    \label{fig:trajectory-filtering}
\end{figure}

\paragraph{Filtering for multimodal-conditioned synthesis tasks.}
We first screen tasks by empirical difficulty. For each task, we sample eight rollouts from our backbone model, Qwen3.5-27B, and evaluate final-answer correctness using an LLM judge, retaining only tasks with a success rate below 50\%. For each retained task, we then synthesize four candidate trajectories. As shown in Figure~\ref{fig:trajectory-filtering}, we evaluate the collected trajectories via interaction-level and task-specific criteria, followed by redundancy and diversity filtering, with several strategies adapted from~\cite{yang2024wrong}:
\begin{itemize}
    \item \textbf{Interaction validity.} We verify the tool-call validity and that intermediate claims are supported by observations available at the corresponding execution step.

    \item \textbf{Tool-chain similarity.}
    We identify redundant trajectories with highly similar sequences of tool actions for the same or closely related tasks, retaining demonstrations that capture distinct reasoning and exploration strategies.

    \item \textbf{Query similarity.}
    We filter semantically redundant queries across tasks to reduce repeated supervision while preserving queries with distinct information needs.

    \item \textbf{Reflective recovery.}
    For trajectories involving failed tool calls or unproductive exploration, we assess whether the model recognizes the issue, uses the available feedback, and adjusts its strategy to make progress.

    \item \textbf{Semantic efficiency.}
    We assess whether reasoning and tool actions contribute to resolving the task, filtering trajectories dominated by repetitive analysis, redundant retrieval, or exploration that yields no useful evidence.

    \item \textbf{Distributional diversity.}
    We assess coverage across task types, domains, and modalities, and limit overrepresented categories to maintain a diverse training corpus.
\end{itemize}

\subsection{Supervised Fine-Tuning}
\label{sec:sft}

We perform SFT on a mixture of open-source and synthetic demonstrations to establish a unified foundation for multimodal search and research. The SFT corpus comprises over \textbf{50K} trajectories, including more than \textbf{19K} from open-source resources and approximately \textbf{31K} generated by our automated synthesis pipelines, spanning both objective search and open-ended research. Joint training across these two paradigms cultivates shared capabilities in visual grounding, cross-modal reasoning, and evidence acquisition, while teaching the model to decompose subquestions, synthesize multi-source evidence, and adapt its outputs to diverse task requirements. We implement full-parameter SFT using MindSpeed-MM \cite{mindspeedmm2024} across 64 NPUs for 3 epochs, jointly updating the language backbone, the vision encoder, and the multimodal adapter (detailed hyperparameters are provided in Appendix~\ref{sec:training_details}). The training objective minimizes the standard autoregressive cross-entropy loss computed exclusively over assistant-generated tokens, masking out user inputs and tool observations. The resulting checkpoint serves as the cold-start initial policy for subsequent mixed-task reinforcement learning.

\subsection{Reinforcement Learning}
\label{sec:rl}

\subsubsection{Policy Optimization}
\label{sec:rl:opt}

We use Group Sequence Policy Optimization (GSPO)~\cite{zheng2025groupsequencepolicyoptimization} to align the policy update with our trajectory-level reward. For each task, we sample $G$ trajectories from the rollout policy and score each trajectory using $R_i=R(y_i)$ from Eq.~\eqref{eq:reward}. Following the dynamic sampling strategy of DAPO~\cite{yu2026dapo}, we retain a group only if it contains at least one correct and one incorrect answer. We continue sampling prompts until the training batch is full. 
For each retained group, we compute the advantages and length-normalized importance ratios as:
\begin{align}
\hat{A}_i
&= \frac{R_i-\operatorname{mean}(R_1,\ldots,R_G)}
        {\operatorname{std}(R_1,\ldots,R_G)}, \label{eq:adv}\\
s_i(\theta)
&= \exp\!\left(
    \frac{1}{|\mathcal{P}_i|}\sum_{t\in\mathcal{P}_i}
    \log\frac{\pi_\theta(y_{i,t}\mid h_{i,t})}
             {\pi_{\theta_{\mathrm{old}}}(y_{i,t}\mid h_{i,t})}
\right). \label{eq:gspo_ratio}
\end{align}
Here, $\mathcal{P}_i$ indexes policy-generated tokens across all turns. Tool observations remain part of the history for subsequent tokens, but only policy-generated tokens contribute to the ratio. We maximize the clipped objective over retained groups,
\begin{equation}
\mathcal{J}_{\mathrm{GSPO}}(\theta)
= \mathbb{E}\!\left[\frac{1}{G}\sum_{i=1}^{G}
\min\!\left(s_i(\theta)\hat{A}_i,\,
\operatorname{clip}(s_i(\theta),1-\varepsilon,1+\varepsilon)\hat{A}_i\right)\right].
\label{eq:gspo}
\end{equation}

\subsubsection{Reward Design}
\label{sec:rl:reward}

We use a composite reward that combines a sparse \emph{outcome reward} with dense \emph{process rewards}:
\begin{equation}
R(y) = R_{\text{out}}(y) + \lambda_{\text{fmt}}\, R_{\text{fmt}}(y) + \lambda_{\text{turn}}\, R_{\text{turn}}(y),
\label{eq:reward}
\end{equation}
where $\lambda_{\text{fmt}}$ and $\lambda_{\text{turn}}$ are scalar weights. 

\paragraph{Outcome reward.}
For QA tasks, we compare the final answer with the reference answer after lowercasing, removing punctuation and articles, and standardizing numeric forms. An exact match receives a reward of~1. Otherwise, an LLM judge assigns a binary reward based on whether the answers are equivalent for the given question, allowing for aliases, paraphrases, and equivalent units or formats. For open-ended tasks, we input the agent-generated report and the scoring rubrics together into the judge model. The judge model scores each criterion on a scale of [0, 0.5, 1], and the final reward score is obtained through normalization.

\paragraph{Format reward.}
The format reward is the fraction of tool calls in a trajectory that pass validation. We check that each call has well-formed XML, includes all required arguments in the expected format, and specifies image coordinates within bounds when applicable. This gives the policy direct feedback on tool-call errors during early training.

\paragraph{Turn reward.}
Outcome supervision evaluates the final answer but provides no direct feedback on when the agent should stop. We observe two failure modes. In \emph{premature termination}, the agent answers before gathering sufficient evidence, which can lead to factual errors when it relies on parametric knowledge for long-tail facts. In \emph{excessive interaction}, the agent repeats actions that no longer advance the task, increasing execution cost and the risk of context overflow.
To discourage both behaviors, we define a reward based on the fraction of the turn budget used. Let $T$ be the number of turns in a trajectory, $T_{\max}$ the turn limit, and $x = T/T_{\max} \in [0,1]$. For thresholds $0 < \tau_1 < \tau_2 \le \tau_3 < \tau_4 < 1$, we define turn reward as:
\begin{equation}
R_{\text{turn}}(x) =
\begin{cases}
-1 + \left(\dfrac{x}{\tau_1}\right)^2,
    & x < \tau_1, \\[6pt]
\dfrac{x - \tau_1}{\tau_2 - \tau_1},
    & \tau_1 \le x < \tau_2, \\[6pt]
1,
    & \tau_2 \le x \le \tau_3, \\[6pt]
1 - \dfrac{x - \tau_3}{\tau_4 - \tau_3},
    & \tau_3 < x \le \tau_4, \\[6pt]
-\left(\dfrac{x - \tau_4}{1 - \tau_4}\right)^2,
    & x > \tau_4.
\end{cases}
\label{eq:turn}
\end{equation}
Every trajectory in the target interval $[\tau_2,\tau_3]$ receives full turn reward, allowing the number of interactions to vary with task demands. On either side of this interval, the reward decreases linearly to zero at $\tau_1$ and $\tau_4$, respectively. Beyond these thresholds, the reward is negative and reaches $-1$ at both extremes, when the agent uses none or all of its turn budget.

\subsubsection{Infra}
\label{sec:rl:rollout}

Unlike single-turn reinforcement learning, multimodal research agents
require long-horizon interactions that interleave model inference with
external tool execution. A single trajectory may involve multiple
rounds of web retrieval, image search, document processing, and
evidence synthesis. The latency of these operations is highly
variable, and different tasks may require substantially different
numbers of interaction turns. Consequently, rollout efficiency is
affected by both external tool latency and the long-tail distribution
of trajectory durations. Furthermore, heterogeneous tasks require
different agent harnesses, tool interfaces, and execution environments.
These characteristics motivate a scalable black-box RL infrastructure
that supports concurrent task execution while decoupling policy
optimization from environment-specific logic.

\begin{figure}[t]
    \centering
    \includegraphics[width=\linewidth]{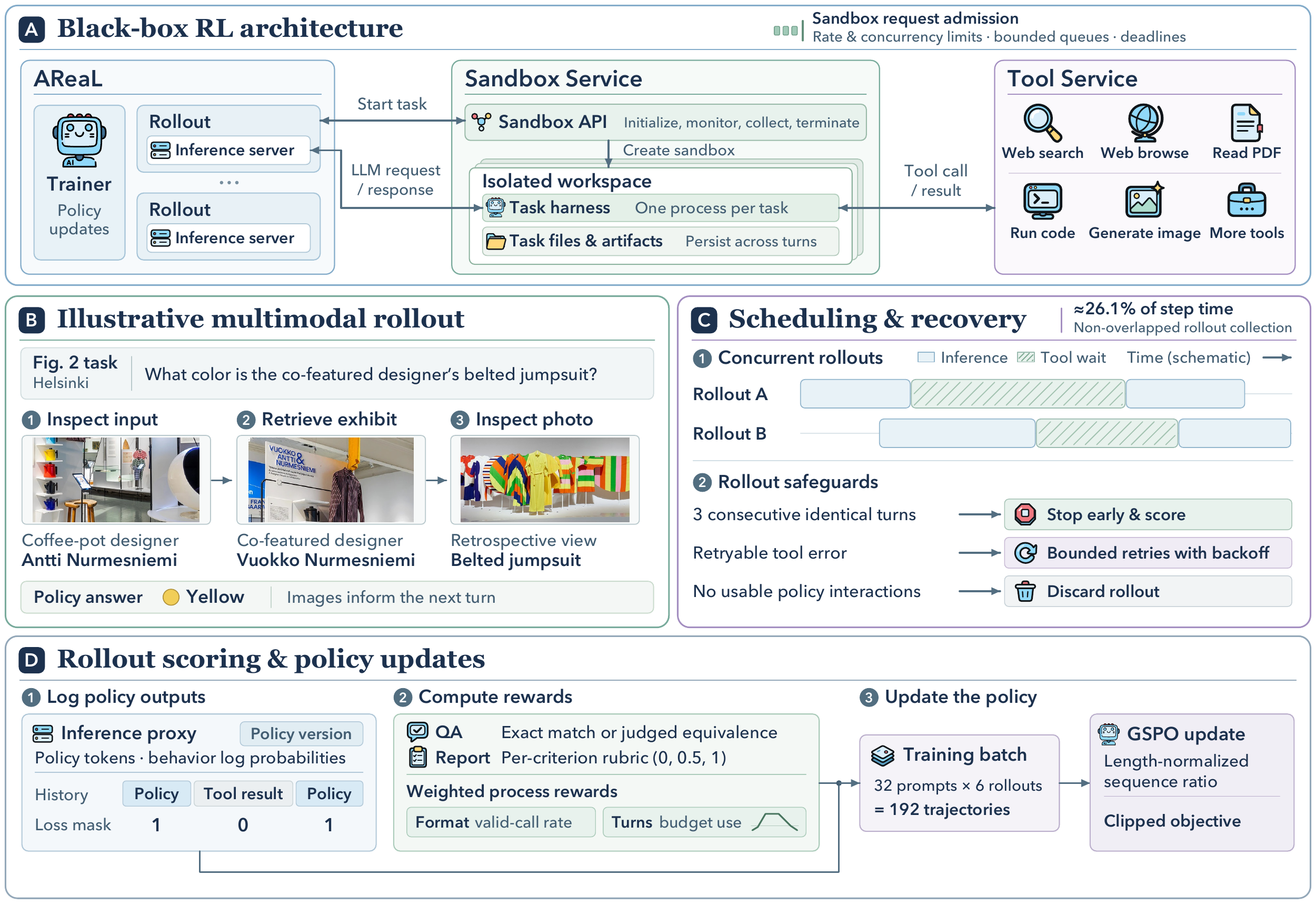}
    \caption{
    \textbf{Black-box RL infrastructure for multimodal research.}
    (A) AReaL manages policy optimization and inference. Each sandbox runs a task harness in an isolated workspace with access to shared tools.
    (B) In the example from Figure~\ref{fig:objective-synthesis}, the agent uses a museum exhibit and a retrospective photograph to identify the color of a jumpsuit.
    (C) Concurrent rollouts overlap inference with tool calls. Repeated turns and tool failures trigger early stopping, retries, or rollout termination.
    (D) The trainer combines recorded interactions with reward scores to update the policy using GSPO.
    }
    \label{fig:blackbox_rl_infra}
\end{figure}

\paragraph{Black-Box Agentic RL.}
We build our reinforcement learning infrastructure on
AReaL~\cite{fu2026areal}, adapting the
AReaL-SWEAgent~\cite{areal_sweagent_2026} framework to heterogeneous
multimodal research tasks. As illustrated in
Figure~\ref{fig:blackbox_rl_infra}, the infrastructure consists of
three main components: (1) AReaL for distributed policy optimization
and asynchronous rollout inference, (2) a custom sandbox service for
task orchestration and isolated execution, and (3) external tools for
multimodal information acquisition and processing.

Our framework separates agent execution from policy optimization.
AReaL orchestrates rollout collection and maintains the trainable
policy, while the sandbox service delegates task execution to native
agent harnesses. Each harness independently manages its reasoning
and tool-use loop, issuing model inference requests through AReaL's 
inference interface. This black-box abstraction
allows heterogeneous harnesses to interact with the same trainable
policy without requiring the trainer to reimplement their internal
execution logic. In our setting, this enables a unified scalable
multi-turn training pipeline.

\paragraph{Sandbox Orchestration and Tool Management.}
To support heterogeneous task environments, we develop a custom 
sandbox service that manages the lifecycle of concurrent agent 
executions. For each task, the service creates an independent 
workspace, prepares the task inputs and associated resources, and 
launches the corresponding agent harness in a separate process. 
This process- and workspace-level isolation keeps each task's execution state, 
intermediate observations, retrieved documents, and generated artifacts separate, 
reducing interference between concurrently executing agents. 
Each workspace persists throughout the trajectory, allowing agents to maintain intermediate research results across multiple interaction turns. 
The sandbox service additionally provides lifecycle management, including task initialization, execution status monitoring, result collection, and process termination.

The sandbox supports different native harnesses without requiring a single fixed tool-use workflow. 
To coordinate access to shared external services, we provide configurable request admission controls, 
including rate limits, concurrency limits, bounded queues, and request deadlines.
 These mechanisms reduce uncontrolled contention for external tool resources during highly concurrent rollout execution.

\paragraph{Trajectory Collection and Policy Interaction.}
Each rollout is associated with an inference session through which
the native harness interacts with the trainable policy. During
execution, AReaL's inference proxy records the policy-generated
tokens, their behavior log probabilities, and the corresponding
policy version information. These records are maintained separately
from the task-level execution trace, allowing the training framework
to reconstruct the model interactions required for policy
optimization without modifying the native agent loop.

Tool responses, including retrieved text and visual observations,
are incorporated into the interaction history as context for
subsequent model generations. However, only policy-generated tokens
contribute to the optimization objective; tool observations are
excluded from the policy loss. Following task execution, the
corresponding evaluator produces a task-specific reward, which is
associated with the collected policy interactions. The resulting
trajectories are assembled into training batches for subsequent
optimization. Decoupling environment execution, interaction recording, and reward evaluation allows diverse agent harnesses to share a unified RL training interface.

\paragraph{Asynchronous Rollout Execution.}
To mitigate the high latency and variability of long-horizon
trajectories, we employ asynchronous rollout execution, allowing
independent trajectories to progress concurrently. When an agent
invokes an external tool, its execution can wait for the tool
response while other trajectories continue generating tokens.
This overlaps tool I/O with model inference and reduces the impact
of individual slow trajectories on overall rollout collection.

Furthermore, AReaL allows rollout generation to overlap with
policy optimization. Completed trajectories can be collected while
other tasks remain in progress, reducing the need to synchronize
all active executions at every training step. The inference
infrastructure maintains policy-version information for generated
tokens, supporting training with asynchronously collected
trajectories while coordinating policy updates and rollout
admission.

Despite this overlap, non-overlapped rollout collection remains a
significant source of training overhead. The non-overlapped rollout collection time approximately accounts for 26.1\% of the step duration. This remaining overhead
motivates additional mechanisms to terminate unproductive
trajectories early and improve robustness against unreliable
tool execution.
\paragraph{Early Termination of Repetitive Trajectories.}
During long-horizon RL, agents may enter degenerate loops in which
they repeatedly generate identical reasoning and tool actions
without acquiring new information. Since repeated interactions
generally provide no additional evidence, such trajectories can
consume substantial inference and tool-execution resources before
reaching the maximum interaction budget.

To mitigate this issue, we detect repetitive behavior by comparing 
the generated content, reasoning, 
and tool calls across consecutive turns. When three consecutive turns produce identical outputs, 
we terminate the rollout early rather than allowing it to exhaust the interaction budget. 
The accumulated trajectory is retained for task-specific evaluation, 
reducing unnecessary computation while preserving training feedback.

\paragraph{Tool-Failure Handling.}
Multimodal research agents depend heavily on external services,
including web search, image retrieval, webpage fetching, and
document processing. These services may encounter transient
network errors, rate limiting, timeouts, or empty responses.
Such failures introduce additional uncertainty into the agent's
interaction environment: an otherwise reasonable search strategy
may fail because a required observation cannot be obtained,
rather than because of an incorrect reasoning decision.

To improve robustness under these conditions, we incorporate bounded retries with backoff mechanisms for supported transient tool failures, preventing unavailable services from being overwhelmed. Recoverable tool errors remain visible in the agent's interaction history, enabling the policy to adjust its search strategy or try alternative actions. Consequently, trajectories containing such errors remain eligible for task-specific evaluation rather than being indiscriminately discarded.

At the rollout collection level, executions that fail to produce
usable policy interactions are rejected, and incomplete training
groups can be replaced during batch assembly. This prevents
unusable execution records from entering policy optimization
while preserving training signals from valid trajectories that
encounter and recover from external tool failures. Together with
repetition-based early termination, these safeguards improve the
robustness and computational efficiency of long-horizon agentic
RL under heterogeneous and imperfect tool environments.

\section{Experiments}
\label{sec:experiments}

\subsection{Evaluation Setup}
\label{sec:experimental_setup}

\paragraph{Benchmarks.}
We evaluate MMSearchArt on 13 benchmarks covering two complementary task categories: multimodal question answering and multimodal deep research.
For multimodal question answering, we use ten challenging benchmarks: MM-BrowseComp (MMBC) \cite{li2026mmbrowsecompcomprehensivebenchmarkmultimodal}, MMSearch-Plus (MMS+) \cite{tao2026mmsearchplusbenchmarkingprovenanceawaresearch}, BrowseComp-V$^3$ (BC-V$^3$) \cite{zhang2026browsecompv3visualverticalverifiable}, VisBrowse (VisB) \cite{zhang2026visbrowsebenchbenchmarkingvisualnativesearch}, BrowseComp-VL (BC-VL) \cite{geng2025webwatcher}, CruxSearch \cite{sun2026cruxsearchbenchmarkingreasoningintensivemultimodal}, MMSearch (MMS) \cite{jiang2025mmsearch}, SimpleVQA \cite{cheng2025simplevqamultimodalfactualityevaluation}, LiveVQA \cite{fu2025seekingupdatinglivevisual}, and FVQA \cite{wang2017fvqafactbasedvisualquestion}.
Together, these benchmarks evaluate multi-hop retrieval, grounding in visual evidence, and cross-modal reasoning.

For multimodal deep research, we use TVIR-Bench \cite{ma2026tvirbuildingdeepresearch}, the multimodal subset of MiroEval \cite{ye2026miroeval}, and MMDeepResearch-Bench \cite{huang2026mmdeepresearchbench} to evaluate long-form research synthesis, factual reliability, and the integration of multimodal evidence.
We report the metrics defined by each benchmark: Textual Assessment (TA), Visual Assessment (VA), and overall scores for TVIR-Bench; synthesis, factuality, process, and overall scores for MiroEval; and FLAE, TRACE, MOSAIC, and overall scores for MMDeepResearch-Bench.

\paragraph{Baselines.}
We compare MMSearchArt against four categories of baselines:
closed-source models, including GPT-5.6-Sol-High \cite{openai2026gpt56sol}, Claude-Opus-4.8 \cite{anthropic2026opus48}, Gemini-3.1-Pro \cite{google2026gemini31pro}, Gemini-3.5-Flash \cite{google2026gemini35flash}, Qwen3.8-Max \cite{qwen2026qwen38max}, and Qwen3.7-Plus \cite{qwen2026qwen37plus};
open-source models, including Kimi-K3 \cite{kimi2026kimik3}, DeepSeek-V4.1-Flash \cite{deepseek2026deepseekv4}, GLM-5.3-Flash \cite{zai2026glm53flash}, and Qwen3.5-397B-A17B \cite{qwen2026qwen35};
post-trained search agents, including REDSearcher-MM \cite{chu2026redsearcher}, DeepVoyager-VL \cite{zhang2026deepvoyagervl}, HyperEyes \cite{li2026hypereyesdualgrainedefficiencyawarereinforcement}, SimpleSearch-VL \cite{dai2026simplesearchvlsimplerecipemultimodal}, LMM-Searcher \cite{du2026longhorizonagenticmultimodalsearch}, and WeAgent-MMSearch \cite{liu2026weagentmmsearch};
and research systems, including MiroThinker-1.7 and Manus.
We evaluate the closed-source and open-source models using our evaluation protocol and report results for the post-trained search agents from their original papers.
We additionally evaluate our backbone model, Qwen3.5-27B, to quantify the gains achieved by MMSearchArt.

\paragraph{Evaluation Protocol.}
For multimodal QA, we allow up to 100 interaction turns per task on MMBC, 50 on VDR, 30 on BC-VL, 15 on VisBrowse, and 20 on each remaining benchmark. We follow each benchmark's official evaluation metrics and use DeepSeek-V4.1-Flash as the judge wherever LLM-based assessment is required. 
Specifically, for MMBC, we take an additional measure to prevent \textbf{evaluation-time answer leakage}. 
Web searches can surface the benchmark's public Hugging Face dataset pages, where questions appear alongside their reference answers. We therefore block access to benchmark-related webpages that expose MMBC questions or reference answers in every MMBC evaluation conducted with our harness.

For multimodal deep research, we use the official evaluation pipelines for MiroEval and TVIR-Bench. For MMDeepResearch-Bench, we retain the official scoring formula and weights, with two changes to the implementation. First, for TRACE, we retrieve cited webpages through the Jina API in place of direct requests via \texttt{urllib}. Second, for MOSAIC, we replace the CLIP image classifier with Qwen3.7-Plus. Before scoring, Qwen3.7-Plus classifies each image as a diagram, a data chart, a table screenshot, or a natural photograph. The predicted category determines which scoring criteria and weights apply to that image.

\subsection{Results}

\paragraph{Multimodal Question Answering}

\begin{table}[t]
\centering
\small

\caption{Performance comparison across multimodal question answering benchmarks.}
\label{table:main}

\setlength{\tabcolsep}{4pt}
\renewcommand{\arraystretch}{1.18}
\setlength{\aboverulesep}{0pt}
\setlength{\belowrulesep}{0pt}
\setlength{\dashlinedash}{2pt}
\setlength{\dashlinegap}{2pt}

\resizebox{\linewidth}{!}{%
\begin{tabular}{l*{6}{c}:*{5}{c}}
\toprule[1pt]

\rule{0pt}{3.5ex}
\textbf{Model}
& \textbf{Params}
& \textbf{MMBC}
& \textbf{MMS+}
& \textbf{BC-V\textsuperscript{3}}
& \textbf{VisB}
& \textbf{CruxSearch}
& \textbf{BC-VL}
& \textbf{MMS}
& \textbf{SimpleVQA}
& \textbf{LiveVQA}
& \textbf{FVQA} \\[5pt]

\midrule[0.5pt]

\rowcolor{GroupBg}
\multicolumn{12}{c}{%
  \rule{0pt}{2.6ex}%
  \textcolor{GroupText}{\textbf{Closed-Source}}%
} \\

\rowcolor{white}
GPT 5.6-Sol-High
& --
& 53.6 & 54.7 & 51.3 & 62.7 & 47.1
& -- & -- & -- & -- & -- \\

Claude Opus 4.8
& --
& 46.0 & 52.4 & 45.3 & 60.4 & --
& -- & -- & -- & -- & -- \\

Gemini 3.1 Pro
& --
& 48.7 & 52.1 & 26.0 & -- & --
& 65.9 & 86.1 & 81.0 & 87.3 & 84.0 \\

Gemini 3.5 Flash
& --
& 37.1 & 53.1 & 40.0 & 62.1 & --
& 45.4 & -- & -- & -- & -- \\

Qwen3.8-Max
& --
& 54.9 & 59.8 & 56.3 & 66.3 & 31.4
& -- & 84.0 & 83.8 & 88.8 & 85.6 \\

Qwen3.7-Plus
& --
& 40.2 & 48.5 & 43.7 & 59.8 & 27.3
& 48.4 & 80.7 & 77.7 & 84.6 & 79.7 \\

\rowcolor{GroupBg}
\multicolumn{12}{c}{%
  \rule{0pt}{2.6ex}%
  \textcolor{GroupText}{\textbf{Open-Source}}%
} \\

\rowcolor{white}
Kimi-K3
& 2.8T
& 47.3 & 63.7 & 52.7 & 60.9 & 51.1
& 64.9 & 82.0 & 81.8 & 88.6 & 83.5 \\

DeepSeek-V4.1-Flash
& 284B
& 54.9 & 53.4 & 47.3 & 60.4 & 39.9
& -- & 83.0 & 79.7 & 80.8 & 79.2 \\

GLM-5.3-Flash
& 320B
& 42.9 & 53.1 & 40.0 & 62.1 & 36.8
& - & 85.7 & 82.3 & 86.2 & 62.6 \\

Qwen3.5-397B-A17B
& 397B
& -- & 42.1 & 31.0 & 52.7 & 	21.1
& 49.4 & 78.3 & 64.4 & 82.3 & 77.1 \\

\rowcolor{GroupBg}
\multicolumn{12}{c}{%
  \rule{0pt}{2.6ex}%
  \textcolor{GroupText}{\textbf{Post-Training Search Agent}}%
} \\

\rowcolor{white}
REDSearcher-MM
& 30B
& 23.5 & 26.6 & -- & -- & --
& 57.2 & 72.9 & -- & 79.3 & -- \\

HyperEyes
& 30B
& -- & 31.5 & -- & -- & --
& 57.9 & 86.9 & -- & 81.6 & 79.3 \\

SimpleSearch-VL
& 30B
& -- & 34.4 & -- & -- & --
& 55.9 & 83.6 & 79.6 & 81.1 & 79.0 \\

LMM-Searcher
& 30B
& 30.1 & 34.8 & -- & 48.3 & --
& -- & 72.3 & -- & -- & -- \\

WeAgent-MMSearch
& 30B
& 28.1 & 37.8 & -- & -- & --
& -- & 77.8 & 77.7 & 81.0 & 79.3 \\

\rowcolor{GroupBg}
\multicolumn{12}{c}{%
  \rule{0pt}{2.6ex}%
  \textcolor{GroupText}{\textbf{Ours}}%
} \\

\rowcolor{white}
Qwen3.5-27B
& 27B
& 31.3 & 37.6 & 31.7 & 48.5 & 16.1
& 47.9 & 77.6 & 74.7 & 84.5 & 76.2 \\

\rowcolor{OursBg}
\textcolor{OursText}{\textbf{MMSearchArt-27B}}
& 27B
& 38.4
& 46.6
& 42.7
& 54.4
& 25.6
& 54.9
& 79.7
& 76.0
& 86.8
& 77.7 \\

\bottomrule[1pt]
\end{tabular}%
}

\end{table}

MMSearchArt-27B improves over its Qwen3.5-27B backbone on all ten multimodal QA benchmarks in Table~\ref{table:main}, raising the unweighted mean score from 52.6 to 58.3. The improvement is most pronounced where the backbone struggles, averaging 8.3 points on the six benchmarks where it scores below 50 and 1.8 points on the remaining four. The largest gain is on BrowseComp-V\textsuperscript{3} (+11.0), where questions require agents to connect visual and textual evidence across multiple browsing steps. CruxSearch and MMSearch-Plus follow with gains of 9.5 and 9.0 points, respectively.

MMSearchArt-27B also outperforms similarly sized post-trained search agents on demanding multimodal search tasks. It surpasses the strongest reported 30B baseline on MMBrowseComp (38.4 vs.\ 30.1 for LMM-Searcher) and MMSearchPlus (46.6 vs.\ 37.8 for WeAgent-MMSearch). Despite its 27B parameter count, MMSearchArt-27B remains competitive with substantially larger recent models on selected benchmarks; on LiveVQA, for instance, it outperforms DeepSeek-V4.1-Flash (86.8 vs.\ 80.8) while approaching Kimi-K3 (88.6). Within the Qwen3.5 family, MMSearchArt-27B outperforms Qwen3.5-397B-A17B on all nine benchmarks with reported scores for both models.

\paragraph{Multimodal Deep Research}

MMSearchArt-27B improves over its Qwen3.5-27B backbone on all three deep research benchmarks in Table~\ref{table:deepresearch}. The clearest gains in report quality concern how the agent synthesizes findings and supports its conclusions. On the multimodal subset of MiroEval, synthesis rises from 65.46 to 68.95, while factuality remains close to the backbone score. On MMDeepResearch-Bench, report quality (FLAE) improves by 3.62 points, and citation grounding (TRACE) rises from 55.21 to 65.43. These gains suggest that the agent more consistently supports its claims with evidence from the sources it cites.

The multimodal evaluation show a clearer gain in composing illustrated reports than in grounding individual statements in visual evidence. On TVIR-Bench, where reports interleave text and figures, visual assessment rises from 66.59 to 72.39 (+5.80), compared with a 1.80-point gain in textual assessment. On MMDeepResearch-Bench, MOSAIC evaluates whether statements about a figure are consistent with what it shows. 

MMSearchArt-27B also outperforms Manus, Gemini Deep Research, and Perplexity Deep Research on every benchmark for which the respective product reports an overall score. On TVIR-Bench, it scores 71.84, ahead of Manus (69.73) and Perplexity Deep Research (61.20). On MiroEval, it scores 70.59, ahead of Gemini Deep Research and Manus. Its strongest relative result is on MMDeepResearch-Bench, where it surpasses Gemini Deep Research as well as Qwen3.8-Max. 

Taken together with the QA results, the gains over the backbone show that MMSearchArt improves both targeted evidence seeking and open-ended evidence synthesis.

\begin{table*}[t]
\centering
\small

\caption{Performance comparison across multimodal deep research
benchmarks. We report textual assessment (TA), visual assessment
(VA), and overall scores on TVIR-Bench; synthesis, factuality,
process, and overall scores on the multimodal subset of MiroEval;
and FLAE, TRACE, MOSAIC, and overall scores on MMDeepResearch-Bench.
``--'' denotes unavailable results. The OpenAI Deep Research scores come from the MiroEval benchmark paper~\cite{ye2026miroeval}.
On MMDeepResearch-Bench, the ChatGPT, Gemini, and Perplexity Deep Research scores come from the original benchmark evaluation~\cite{huang2026mmdeepresearchbench}. Our runs use the modified TRACE and MOSAIC implementations described above.}
\label{table:deepresearch}

\setlength{\tabcolsep}{4pt}
\renewcommand{\arraystretch}{1.18}
\setlength{\aboverulesep}{0pt}
\setlength{\belowrulesep}{0pt}

\resizebox{\linewidth}{!}{%
\begin{tabular}{lc*{11}{c}}
\toprule[1pt]

\rule{0pt}{3.5ex}
\textbf{Model}
& \textbf{Params}
& \multicolumn{3}{c}{\textbf{TVIR-Bench}}
& \multicolumn{4}{c}{\textbf{MiroEval (Multimodal)}}
& \multicolumn{4}{c}{\textbf{MMDeepResearch-Bench}} \\[3pt]

\cmidrule(lr){3-5}
\cmidrule(lr){6-9}
\cmidrule(lr){10-13}

\rule{0pt}{2.8ex}
& 
& \textbf{TA}
& \textbf{VA}
& \textbf{Overall}
& \textbf{Synth.}
& \textbf{Fact.}
& \textbf{Process}
& \textbf{Overall}
& \textbf{FLAE}
& \textbf{TRACE}
& \textbf{MOSAIC}
& \textbf{Overall} \\[5pt]
\midrule[0.5pt]

\rowcolor{GroupBg}
\multicolumn{13}{c}{%
  \rule{0pt}{2.6ex}%
  \textcolor{GroupText}{\textbf{Post-Training Agemt Product}}%
} \\

\rowcolor{white}

Manus & - 
& 69.42 & 70.04 & 69.73 
& 54.3 & 70.0 & 61.8 & 62.0
& -- & -- & -- & -- \\

Gemini Deep Research & -
& 58.52 & - & -
& 66.4 & 73.7 & 64.1 & 68.1
& -- & -- & -- & 49.41  \\

Perplexity Deep Research & -
& 68.95 & 53.46 & 61.20
& -- & -- & -- & --
& -- & -- & -- & 37.55 \\

TVIR-Agent & - 
& 70.12 & 78.76 & 74.44 
& -- & -- & -- & --
& -- & -- & -- & -- \\

OpenAI Deep Research & -
& -- & -- & --
& 66.7 & 77.0 & 66.8 & 70.2
& -- & -- & -- & -- \\

ChatGPT Deep Research (o3-mini) & -
& -- & -- & --
& -- & -- & -- & --
& -- & -- & -- & 29.50 \\

MiroThinker-1.7
& - 
& -- & -- & --
& 69.0 & 78.4 & 67.4 & 71.6
& -- & -- & -- & -- \\

\rowcolor{GroupBg}
\multicolumn{13}{c}{%
  \rule{0pt}{2.6ex}%
  \textcolor{GroupText}{\textbf{LLM with Harness}}%
} \\

\rowcolor{white}

Qwen3.8-Max
& 2.4T
& 73.73 & 74.78 & 74.26
& 78.32 & 77.30 & 74.70 & 76.77
& 55.90 & 55.50 & 56.91 & 55.67 \\

GLM-5.3-flash
& 320B
& 73.36 & 68.83 & 71.09
& 78.21 & 79.67 & 78.49 & 79.25
& 59.12 & 57.37 & 54.60 & 56.52 \\

Qwen3.8-27B
& 27B
& 72.99 & 61.74 & 64.49
& -- & -- & -- & --
& 52.30 & 51.21 & 54.88 & 51.98 \\

\rowcolor{GroupBg}
\multicolumn{13}{c}{%
  \rule{0pt}{2.6ex}%
  \textcolor{GroupText}{\textbf{Ours}}%
} \\

\rowcolor{OursBg}
Qwen3.5-27B
& 27B
& 69.49 & 66.59 & 68.04
& 65.46 & 74.08 & 69.70 & 69.75
& 57.02 & 55.21 & 58.24 & 54.64 \\

\rowcolor{OursBg}
\textcolor{OursText}{\textbf{MMSearchArt-27B}}
& 27B
& 71.29 & 72.39 & 71.84
& 68.95 & 74.20 & 68.80 & 70.59
& 60.64 & 65.43 & 57.08 & 58.46 \\

\bottomrule[1pt]
\end{tabular}%
}

\end{table*}

\subsection{Analysis}
\label{sec:experimental-analysis}

Post-training improves MMSearchArt-27B not simply by searching more, but by changing how the agent acquires, connects, and acts on external evidence. Below, we examine why gains concentrate on multi-step visual search and citation-grounded research, how tool-calling strategies evolve during evaluation, and how these behaviors emerge during reinforcement learning.

\subsubsection{Evidence Acquisition and Interpretation}
\label{sec:analysis-evidence}

Across multimodal QA benchmarks, post-training delivers its strongest gains where an early visual observation must steer the next search step. In Table~\ref{table:main}, improvements are concentrated on multi-hop search benchmarks such as BrowseComp-V$^3$, CruxSearch, and MMSearch-Plus, whereas factual QA benchmarks that often settle in a single lookup show smaller gains. This asymmetry reflects a difference in the primary bottleneck. Short factual queries can frequently be answered from a direct lookup or prior knowledge, whereas multi-step search tasks fail whenever the model treats each search independently instead of carrying an entity or constraint discovered in one visual source into the next query. Because our dependency-aware synthetic tasks forbid shortcut bypasses, post-training specifically strengthens this cross-page visual-to-textual handoff.

On open-ended deep research benchmarks, post-training primarily improves document-level synthesis and citation grounding while exposing a clear boundary in claim-level chart reading. In Table~\ref{table:deepresearch}, MiroEval synthesis, report quality on FLAE, and citation grounding on TRACE all advance markedly, indicating that the agent organizes multi-source evidence more coherently and anchors written claims more reliably to cited pages. Comparing the two visual research metrics reveals a finer distinction. Visual assessment on TVIR-Bench improves substantially, whereas MOSAIC on MMDeepResearch-Bench dips slightly. Selecting relevant figures and weaving them cleanly into an illustrated report strengthens overall visual presentation on TVIR-Bench, yet ensuring that every specific number or trend in the prose matches a complex chart on MOSAIC demands stricter claim-level visual checking. Post-training therefore improves evidence selection, synthesis, and citation support at the report level, while leaving fine-grained text-to-figure verification as a clear direction for future work.

\subsubsection{Tool Use During Search}
\label{sec:behavioral-analysis}

\begin{figure}[htbp]
\centering
\includegraphics[width=\linewidth]{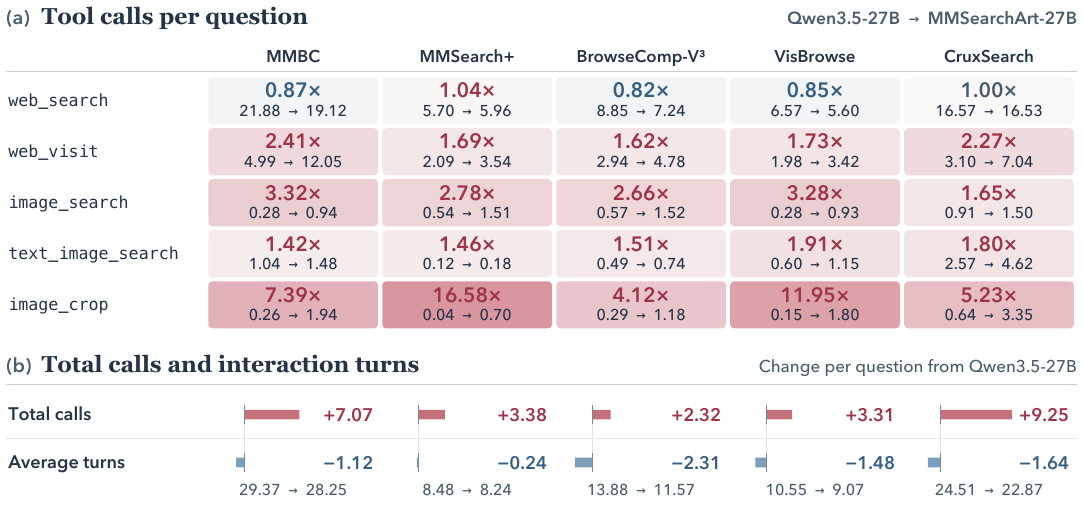}
\caption{Tool use during evaluation of Qwen3.5-27B and the final MMSearchArt-27B checkpoint across five search benchmarks. (a) For each tool in the figure (see Table~\ref{tab:tools}), cells show the final-to-backbone ratio above the two per-question means. Shading indicates log-ratio magnitude. The \texttt{web\_visit} tool retrieves and summarizes webpages. (b) Bars show changes in total calls and average turns per question on a common scale. Total calls sum the five tools, and a single turn may execute multiple calls in parallel. Backbone means for the first four benchmarks come from archived traces and are rounded for display.}
\label{fig:search-tool-behavior}
\end{figure}

Evaluation tool traces across five multimodal search benchmarks show that post-training shifts the agent from repetitive keyword querying toward active evidence inspection. As illustrated in Figure~\ref{fig:search-tool-behavior}(a), MMSearchArt-27B keeps keyword web search flat or slightly lower than the backbone while expanding webpage visits and every visual tool across all five benchmarks, with particularly pronounced jumps in image cropping and reverse image search. This behavioral shift directly explains the accuracy gains on visually demanding queries. Search snippets rarely contain the fine-grained provenance or local visual details needed to resolve ambiguous targets. Instead of repeatedly rephrasing text queries when stuck, the trained agent opens retrieved pages, crops into local regions, and uses visual searches to resolve entities before moving to the next hop.

Crucially, this deeper inspection does not lengthen the conversation, because the trained policy learns to issue independent tool calls in parallel. Across all five benchmarks in Figure~\ref{fig:search-tool-behavior}(b), total tool calls increase substantially while average interaction turns drop on every benchmark, raising mean calls per turn by roughly 30\% to 57\%. In long-horizon search, turns are the scarce resource because sequential steps that depend on an earlier answer cannot be collapsed. By batching independent queries, page visits, or visual lookups into a single turn, the agent gathers broader evidence without spending extra turns, preserving its interaction budget for truly dependent reasoning hops.

\subsubsection{RL Training Dynamics}
\label{sec:openqa-training-dynamics}

\begin{figure}[htbp]
\centering
\includegraphics[width=\linewidth]{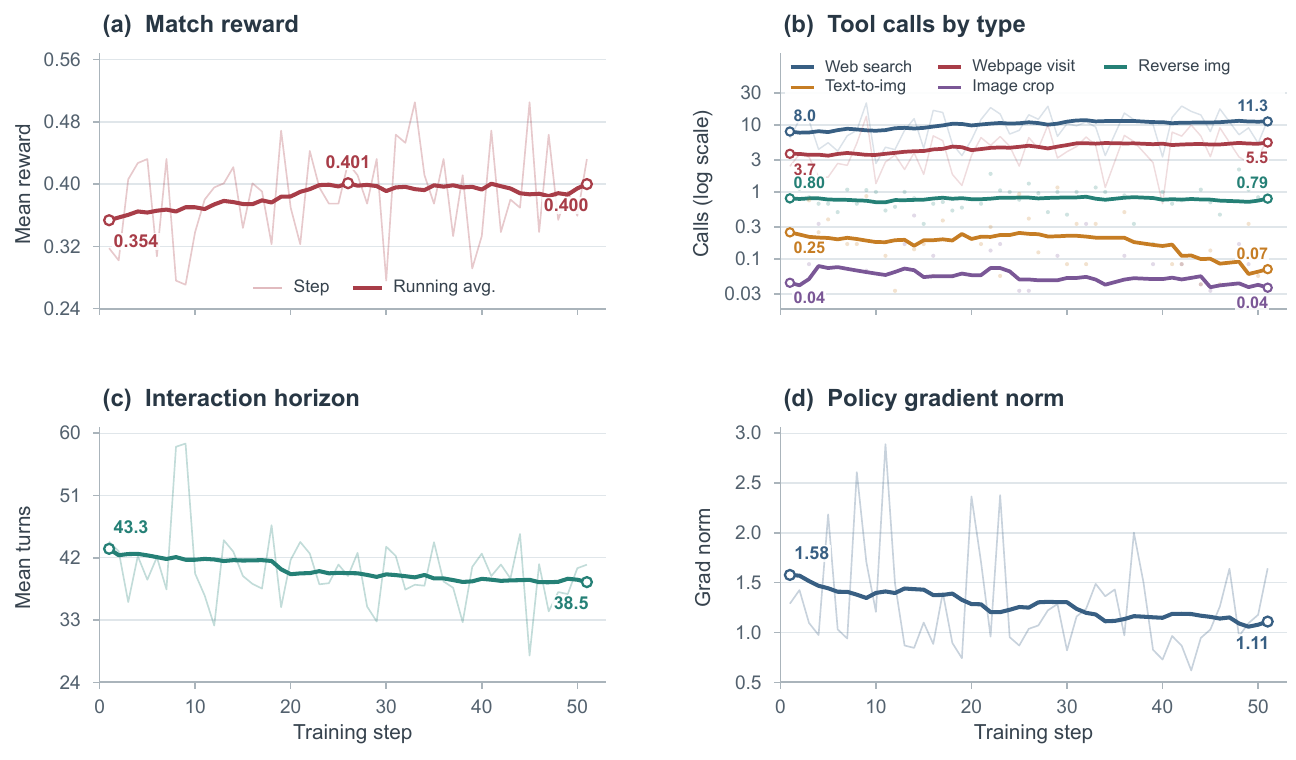}
\caption{\textbf{Mixed-task RL training dynamics over 51 asynchronous steps.} Light lines and markers show individual training steps, and dark lines show centered running averages ($\pm$10-step radius, up to 21 steps per window). (a)~Batch mean match reward. (b)~Per-trajectory tool calls broken down across all five search tools on the objective search subset (log scale). (c)~Mean conversation turns per rollout. (d)~Policy gradient norm.}
\label{fig:openqa-training-dynamics}
\end{figure}

Training logs from our mixed-task asynchronous RL run show how higher answer accuracy and parallel tool efficiency co-evolve during optimization. Figure~\ref{fig:openqa-training-dynamics} tracks 51 optimization steps initialized from the SFT checkpoint under a 128K context window, a 50-round interaction limit, and turn penalties, using W\&B-style centered running averages ($\pm$10-step radius) to expose underlying trends beneath batch-level variance.

Because SFT already establishes reliable tool-use mechanics, RL spends its optimization budget improving search decisions rather than learning formatting from scratch. In Figure~\ref{fig:openqa-training-dynamics}(a), mean match reward climbs steadily across the first half of training and then holds a stable plateau around 0.40, yielding a sustained +0.050 lift in the second half of the run compared with the opening ten steps. Individual steps still vary widely because each batch mixes heterogeneous multimodal tasks of differing difficulty, yet the smoothed trajectory advances cleanly without reward collapse.

Reading fine-grained tool usage alongside interaction horizon reveals the mechanism behind this reward gain. On the objective search subset, RL does not inflate all tools uniformly (Figure~\ref{fig:openqa-training-dynamics}b). Instead, it selectively expands high-yield evidence gathering, most notably web search and webpage visits, while keeping reverse image search and image cropping active and cutting back less productive text-to-image queries. Over the exact same steps, mean conversation turns decline steadily under the turn penalty (Figure~\ref{fig:openqa-training-dynamics}c). The combination of rising tool activity and shrinking turn count shows that the parallel, evidence-dense search strategy observed at evaluation emerges directly during RL rather than solely from SFT imitation.

Finally, optimization remains well controlled throughout asynchronous training. Policy gradient norm trends smoothly downward without divergence spikes (Figure~\ref{fig:openqa-training-dynamics}d). Additional run diagnostics confirm the same stability: policy KL divergence stays tightly bounded near $5 \times 10^{-4}$, and mean response length remains steady around 30.6K tokens with only 2.8\% length clipping. Accuracy improvements therefore stem from more deliberate, evidence-driven tool use rather than runaway trajectory length or policy drift.

Taken together, the benchmark breakdown, evaluation traces, and RL training curves tell a coherent story. Post-training teaches MMSearchArt-27B to inspect visual and webpage sources more actively, batch independent lookups into fewer turns, and carry intermediate findings across steps, while pinpointing claim-level chart verification as a concrete priority for future work.

\subsubsection{Dataset Statistics}
  
\begin{figure}[t]
    \centering
    \includegraphics[width=\columnwidth]{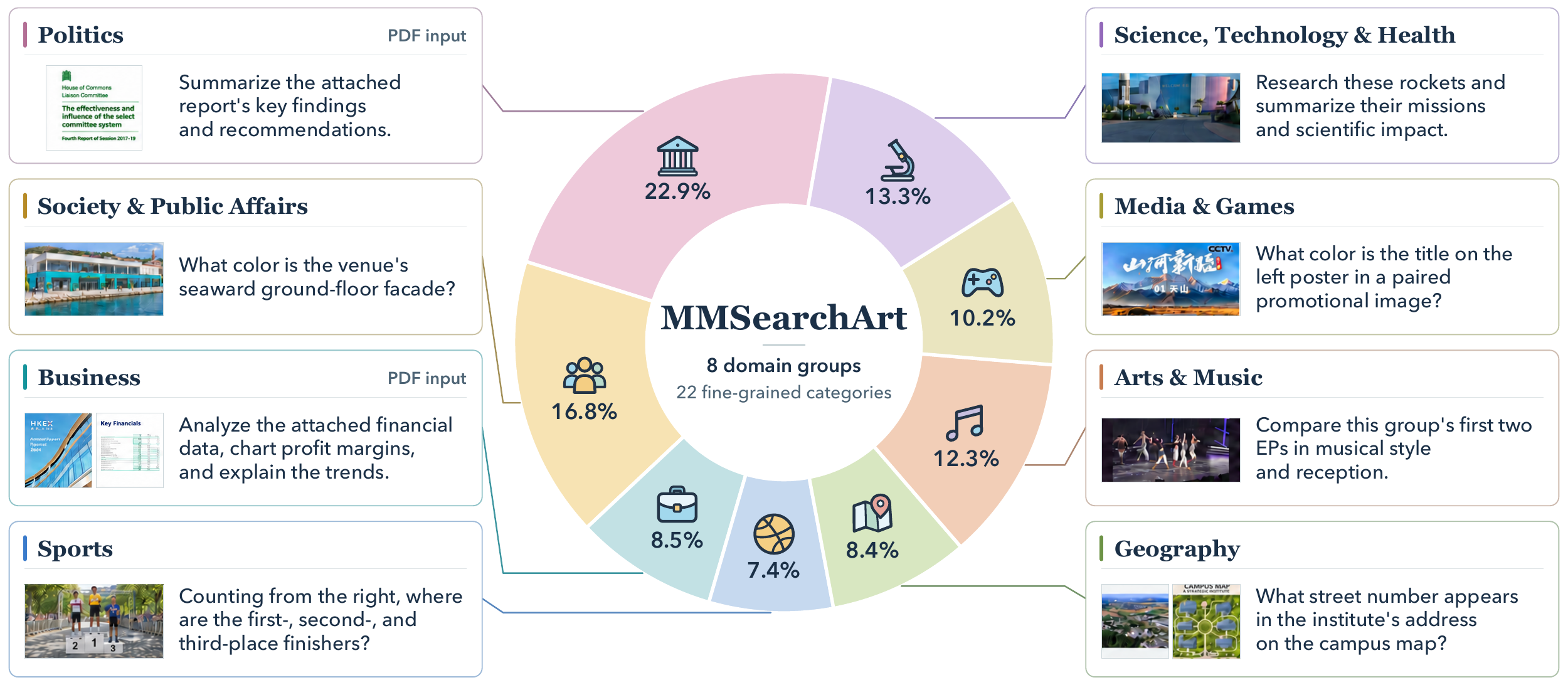}
    \caption{Domain distribution of our synthetic tasks.}
    \label{fig:distributiondomain}
\end{figure}

As illustrated in Figure~\ref{fig:distributiondomain}, our synthetic tasks span 22 fine-grained domain categories grouped into eight high-level domain groups across the humanities, social sciences, natural sciences, and applied disciplines. The dataset pairs societal, political, and cultural subjects—such as politics, society, art, history, and law—with scientific and technical domains, including astronomy, biology, chemistry, medicine, engineering, and computer science. The distribution is non-uniform: politics and society account for a substantial share of the tasks, whereas scientific and technical groups span a broader range of specialized subfields. This coverage complements the mixture of visual question-answering and open-ended research tasks introduced earlier, adding topical breadth alongside varied task objectives and output formats. Exposing agents to such diverse domains broadens their coverage of specialized terminology, evidence sources, and information needs during training, supporting multimodal evidence acquisition and synthesis across subject areas.

\section{Related Work}
\label{sec:related_work}

\subsection{Multimodal Search and Deep Research}
\label{sec:related_multimodal_research}

Multimodal search agents augment visual understanding with external evidence acquisition, allowing models to address knowledge-intensive questions beyond their parametric knowledge. 
Recent search agents integrate external evidence acquisition with model reasoning, evolving from vision--web collaboration~\citep{zhang2024vsa} to reinforcement learning of adaptive, multi-turn search policies in textual and multimodal settings~\citep{jin2025searchr1,wu2025mmsearchr1}. Subsequent multimodal approaches commonly combine supervised initialization with reinforcement learning, using trajectory imitation and reward-driven optimization to improve tool selection and coordination across retrieval and visual reasoning tasks~\citep{geng2025webwatcher,narayan2025deepmmsearchr1,hong2025deepeyesv2}.
Recent work increasingly integrates visual evidence into intermediate reasoning and subsequent retrieval, supporting sustained multimodal search~\citep{zhang2026deepvoyagervl,li2026onesearchvl,dai2026simplesearchvlsimplerecipemultimodal,tao2026racelearningmultimodalsearch}. For example, WeAgent-MMSearch~\citep{liu2026weagentmmsearch} maintains persistent references to retrieved images, enabling continued visual inspection and reuse within native text--vision interactions. These approaches advance sustained multimodal evidence gathering, while their principal evaluations emphasize factual information seeking and answer composition rather than the quality of complete research reports.

Report-oriented multimodal deep research agents require synthesizing evidence into coherent narratives and integrating visual content that supports the analysis. Recent systems address these requirements through planning, evidence collection, and structured writing, producing reports that interleave text with images and visualizations~\citep{yang2025multimodaldeepresearcher,ye2026deepreporter,ma2026tvir}. Verification and adaptive visualization planning help align visual content with the narrative and its supporting sources, improving citation reliability, cross-modal consistency, and numerical fidelity~\citep{zhang2026ptah,yue2026feca}. Evaluation has likewise expanded beyond answer correctness to assess multimodal retrieval, report quality, citation grounding, and the research process~\citep{ye2026deepreporter,huang2026mmdeepresearchbench,ye2026miroeval}, emphasizing the need to train agents for both evidence acquisition and document-level synthesis.

\subsection{Scaling Task Synthesis and Agentic Reinforcement Learning}
\label{sec:related_task_scaling_rl}

Scalable agent training increasingly combines task synthesis with interactive environments and verifiable feedback. Recent pipelines generate diverse tool-use tasks and trajectories, while environment-synthesis frameworks also construct executable environments with task-specific validators~\citep{kimi2025kimik2,song2026envscaler,dong2026agentworld}. These approaches broaden training coverage and provide controlled settings for stateful interaction and reward computation. Apodex1.1~\citep{apodex2026apodex11} expands verifiable file, search, and code tasks to address observed capability gaps. 
Scaling reinforcement learning also requires balancing exploration, computational efficiency, and feedback quality. Interaction-horizon curricula gradually increase the number of interaction steps available to agents, enabling broader exploration as training progresses~\citep{xi2025agentgymrl}. MiMo~\citep{xiaomi2026mimov26} scales training throughput, diversifies environments and agent harnesses, and allocates more computation to reward evaluation, supported by asynchronous training across heterogeneous tasks. These developments suggest that scaling multimodal research agents requires coordinated design of diverse tasks, reproducible execution environments, and reliable supervision for both intermediate decisions and final deliverables.

\section{Conclusion}
\label{sec}

We presented MMSearchArt, a unified agent that brings multimodal question answering and open-ended research into a shared post-training framework. Our approach couples task diversity with explicit evidence dependencies: objective tasks require intermediate visual discoveries to guide subsequent search, while research assignments are grounded in topic-specific file environments and evaluated against task-specific rubrics. This complementary task mixture supports learning across visual interpretation, evidence acquisition, and research synthesis. Through quality-controlled trajectory generation, mixed-task supervised fine-tuning, and reinforcement learning across multiple harnesses, MMSearchArt integrates these capabilities within a single policy. Task-specific rewards, including pointwise rubric assessments and pairwise preferences for research outputs, provide feedback aligned with different evaluation requirements.

Evaluations on eight benchmarks demonstrate the effectiveness of this approach. Built on Qwen3.5-27B, MMSearchArt improves the average score across ten objective question-answering benchmarks from 52.6 to 58.3, with gains on every benchmark, while also improving performance on open-ended research tasks. These results support the value of combining visually dependent task construction with unified training across verifiable and open-ended objectives, providing a practical foundation for developing more broadly capable multimodal research agents.

\begingroup
\renewcommand{\thefootnote}{\fnsymbol{footnote}}
\setcounter{footnote}{0}

\section{Contributions}
\paragraph{Cores:} Xiaohan Yu, Liyan Liu, Tao Xu, Xiangnan Chen, Li Huang, Ziao Ma, Zhuo Tao, Jinchao Ma, Minhao Sun, Haley Li, Huanyao Zhang, Ying Wang, Chao Feng, Lang Mei, Sichen Kang, Zewei Pan, Zhenan Fan, Siyu Mo, Yunkun Xu, Jiang Hao, Chong Chen\footnote{Team Leader}.

\paragraph{Academic Contributors (in alphabetical order by surname initial):} Zhijing Wu (Beijing Institute of Technology), Wentao Zhang (Peking University). 

\endgroup

\bibliographystyle{plainnat}
\bibliography{ref}

\newpage
\appendix

\setcounter{footnote}{0}

\section{Training Details}
\label{sec:training_details}
\subsection{Tools}
MMSearchArt operates in a sandbox environment equipped with tools for web retrieval, visual inspection, local document processing, and code execution. Table~\ref{tab:tools} summarizes all the available tool interfaces and their functions.

\begingroup
\ifdefined\ADLinactivate
  \ADLinactivate
\fi
\small
\makeatletter
\let\ToolsSavedRuleColor\CT@arc@
\makeatother
\definecolor{PromptAccent}{HTML}{782F40}
\definecolor{PromptBackground}{HTML}{FCF8F9}
\definecolor{PromptBorder}{HTML}{DCC8CE}
\colorlet{ToolInk}{PromptAccent}
\colorlet{ToolMuted}{PromptAccent!80!black}
\colorlet{ToolHeader}{PromptAccent}
\colorlet{ToolBand}{PromptBackground}
\colorlet{ToolRule}{PromptBorder}

\setlength{\tabcolsep}{7pt}
\setlength{\arrayrulewidth}{0.6pt}
\setlength{\extrarowheight}{4pt}
\renewcommand{\arraystretch}{1.06}
\setlength{\LTleft}{0pt}
\setlength{\LTright}{0pt}
\setlength{\LTcapwidth}{\linewidth}
\setlength{\aboverulesep}{0pt}
\setlength{\belowrulesep}{0pt}
\arrayrulecolor{ToolRule}

\newcommand{\ToolName}[1]{%
  \leavevmode{\color{ToolInk}\fontsize{8.4}{10}\selectfont\ttfamily #1}}
\newcommand{\ToolGroup}[2]{%
  \rowcolor{ToolBand}%
  \multicolumn{3}{|l|}{\rule[-4pt]{0pt}{18pt}%
    \color{ToolInk}\sffamily\bfseries
    {\footnotesize #1}\hspace{0.8em}#2}\\*}

\begin{longtable}{|
    >{\raggedright\arraybackslash}p{\dimexpr0.24\linewidth-2\tabcolsep-0.4pt\relax}
    >{\raggedright\arraybackslash}p{\dimexpr0.42\linewidth-2\tabcolsep-0.4pt\relax}
    >{\raggedright\arraybackslash}p{\dimexpr0.34\linewidth-2\tabcolsep-0.4pt\relax}
|}
\caption{Tools supporting multimodal research and report generation.}
\label{tab:tools} \\[4pt]
\toprule[0.6pt]
\rowcolor{ToolHeader}
\rule[-4pt]{0pt}{18pt}\color{white}\sffamily\bfseries Tool
& \rule[-4pt]{0pt}{18pt}\color{white}\sffamily\bfseries Description
& \rule[-4pt]{0pt}{18pt}\color{white}\sffamily\bfseries Implementation \\
\midrule[0.5pt]
\endfirsthead

\toprule[0.6pt]
\rowcolor{ToolHeader}
\rule[-4pt]{0pt}{18pt}\color{white}\sffamily\bfseries Tool
& \rule[-4pt]{0pt}{18pt}\color{white}\sffamily\bfseries Description
& \rule[-4pt]{0pt}{18pt}\color{white}\sffamily\bfseries Implementation \\
\midrule[0.5pt]
\endhead

\bottomrule[1.0pt]
\endlastfoot

\ToolGroup{1}{Web retrieval and evidence acquisition}
\midrule[1.0pt]
\rowcolor{white}
\ToolName{web\_search}
& Search the web and return page titles, URLs, and snippets.
& Serper API. \footnote{\url{https://serper.dev/}} \\[4pt]
\midrule[0.3pt]
\ToolName{web\_visit}
& Return a webpage summary tailored to a specified research goal.
& Jina \footnote{\url{https://jina.ai/}} crawling followed by LLM-based summarization. \\[4pt]
\midrule[0.3pt]
\ToolName{fetch\_webpage}
& Retrieve the full content of a webpage.
& Jina crawling and Markdown extraction. \\[4pt]
\midrule[1.0pt]

\ToolGroup{2}{Visual retrieval and inspection}
\midrule[1.0pt]
\rowcolor{white}
\ToolName{text\_image\_search}
& Search images using text queries and return titles, URLs, and thumbnails.
& Serper API. \\[4pt]
\midrule[0.3pt]
\ToolName{image\_search}
& Find matching or similar images from a reference image and return titles, URLs, and thumbnails.
& Serper API. \\[4pt]
\midrule[0.3pt]
\ToolName{fetch\_image}
& Download a retrieved image thumbnail to the workspace.
& \\[4pt]
\midrule[0.3pt]
\ToolName{image\_crop}
& Crop an image to inspect a specified region.
& Bounding-box cropping. \\[4pt]
\midrule[1.0pt]

\ToolGroup{3}{Local document processing}
\midrule[1.0pt]
\rowcolor{white}
\ToolName{get\_file\_info}
& Inspect file type, page count, and text-layer availability.
&  \\[4pt]
\midrule[0.3pt]
\ToolName{convert\_document}
& Convert non-PDF documents into searchable Markdown.
&  \\[4pt]
\midrule[0.3pt]
\ToolName{read\_pdf\_pages}
& Read text from selected PDF pages.
& Native text-layer extraction; 1--3 pages per call. \\[4pt]
\midrule[0.3pt]
\ToolName{render\_pdf\_pages}
& Render PDF pages for visual inspection.
& Page rasterization without OCR. \\[4pt]
\midrule[0.3pt]
\ToolName{list\_pdf\_images}
& List embedded PDF images and their source pages.
&  \\[4pt]
\midrule[0.3pt]
\ToolName{extract\_pdf\_image}
& Extract a selected image from a PDF.
& Candidate-ID lookup; source-page metadata retained. \\[4pt]
\midrule[1.0pt]

\ToolGroup{4}{Content search and navigation}
\midrule[1.0pt]
\rowcolor{white}
\ToolName{search\_content}
& Locate keyword matches within a file or content artifact.
&  \\[4pt]
\midrule[0.3pt]
\ToolName{read\_content\_chunk}
& Read a specified range of a content artifact.
& Character-offset slicing; up to 8,000 characters. \\[4pt]
\midrule[0.3pt]
\ToolName{summarize\_content}
& Generate a navigation summary of a content artifact.
&  \\[4pt]
\midrule[1.0pt]

\ToolGroup{5}{Analysis, generation, and workflow control}
\midrule[1.0pt]
\rowcolor{white}
\ToolName{run\_code}
& Execute calculations, file operations, and visualizations.
& Bounded Python execution; 1--120 s timeout. \\[4pt]
\midrule[0.3pt]
\ToolName{generate\_image}
& Generate non-evidentiary illustrations for reports.
&  \\[4pt]
\midrule[0.3pt]
\ToolName{finish\_research}
& Finalize selected sources, assets, inputs, and research gaps.
& Inventory validation and locking. \\[4pt]

\end{longtable}
\makeatletter
\global\let\CT@arc@\ToolsSavedRuleColor
\makeatother
\endgroup

\subsection{Supervised Fine-Tuning}

\paragraph{Training Setups}

We fine-tune Qwen3.5-27B on the high-quality trajectories retained after filtering. Each trajectory preserves the multi-turn interaction history, with textual and visual tool observations serving as context for predicting subsequent assistant responses and tool calls. Table~\ref{tab:sft-config} summarizes the training configuration.

\begin{table}[htbp]
    \renewcommand{\arraystretch}{1.18}
    \centering
    \caption{Supervised fine-tuning configuration.}
    \label{tab:sft-config}
    \begin{tabular}{ll}
        \toprule
        Parameter & Configuration \\
        \midrule
        Training epochs & 3 \\
        Learning rate & $1 \times 10^{-6}$ \\
        LR scheduler & Cosine\\
        Warmup ratio & 0.1\\
        Weight Decay & 0\\
        Gradient clipping & 1.0\\
        Optimizer & AdamW \\
        Global / micro batch size & 128 / 1 \\
        Maximum sequence length & 262,144 tokens \\
        Precision & BF16 \\
        Packing & Disabled \\
        TP/ CP/ PP/ DP & (1, 8, 1, 8) \\
        \bottomrule
    \end{tabular}
\end{table}

\begin{table}[htbp]
    \renewcommand{\arraystretch}{1.18}
    \centering
    \caption{Reinforcement learning configuration.}
    \label{tab:rl-config}
    \begin{tabular}{ll}
        \toprule
        Parameter & Configuration \\
        \midrule
        Training epochs & 3 \\
        Learning rate & $1 \times 10^{-6}$ \\
        LR Scheduler & Constant \\
        Warmup Steps & 0 \\
        Weight Decay & 0 \\
        KL penalty & Disabled \\
        Entropy bonus & 0 \\
        Group size $G$ (samples per prompt) & 6 \\
        Global batch size (prompts / samples) & 32 / 192 \\
        Mini-batch size & 16 \\
        Micro batch size per GPU & 1 \\
        Maximum prompt / response length & 40k / 88k tokens (128k total) \\
        Maximum agent turns & 50 \\
        Precision & BF16 \\
        Rollout engine & vLLM (TP = 4) \\
        Parallelism & 96 NPUs, 6 nodes (4 rollout + 2 training) \\
        \bottomrule
    \end{tabular}
\end{table}

\subsection{Webpage Summarization}

\definecolor{PromptAccent}{HTML}{782F40}
\definecolor{PromptBackground}{HTML}{FCF8F9}
\definecolor{PromptBorder}{HTML}{DCC8CE}

\begin{tcolorbox}[
    enhanced,
    breakable,
    title={Prompt for Webpage Summary},
    fonttitle=\sffamily\bfseries,
    fontupper=\small,
    fontlower=\small,
    colback=PromptBackground,
    colframe=PromptBorder,
    colbacktitle=PromptAccent,
    coltitle=white,
    colbacklower=white,
    boxrule=0.6pt,
    titlerule=0pt,
    arc=1.5mm,
    outer arc=1.5mm,
    left=4mm,
    right=4mm,
    top=3mm,
    bottom=3mm,
    toptitle=2mm,
    bottomtitle=2mm,
    before skip=12pt,
    after skip=12pt,
    segmentation style={
        solid,
        draw=PromptBorder,
        line width=0.5pt
    },
    before upper={\setlength{\parindent}{0pt}},
    before lower={\setlength{\parindent}{0pt}}
]

Please process the following webpage content according to the
user's information goal.

\medskip
{\bfseries\color{PromptAccent} Webpage Content}
\par\smallskip
\texttt{\{webpage\_content\}}

\medskip
{\bfseries\color{PromptAccent} User Goal}
\par\smallskip
\texttt{\{goal\}}

\medskip
{\bfseries\color{PromptAccent} Task Guidelines}

\begin{enumerate}[
    leftmargin=1.8em,
    label=\textcolor{PromptAccent}{\bfseries\arabic*.},
    labelsep=0.6em,
    topsep=5pt,
    itemsep=7pt,
    parsep=0pt
]
    \item \textbf{Content Scanning (Rationale).}
    Locate the sections of the webpage that are directly relevant
    to the user's information goal.

    \item \textbf{Evidence Extraction.}
    Extract all important supporting information without omission.
    Preserve the original context as much as possible rather than
    paraphrasing. The extracted evidence may span multiple paragraphs
    when necessary.

    \item \textbf{Summary Generation.}
    Produce a concise, logically organized summary that prioritizes
    clarity and explicitly reflects how the extracted information
    contributes to the user's goal.
\end{enumerate}

\medskip
{\bfseries\color{PromptAccent} Constraint}
\par\smallskip
Remove distracting or irrelevant content (e.g., advertisements,
invalid hyperlinks, navigation elements, and other non-informative
text) before performing extraction.

\tcblower

{\bfseries\color{PromptAccent} Output Format}
\par\medskip

{\ttfamily
\#\# Rationale:\par
...\par\medskip
\#\# Evidence:\par
...\par\medskip
\#\# Summary:\par
...
}

\end{tcolorbox}

\clearpage
\section{Multimodal Search Cases}
\label{sec:search-cases}

The three synthetic training cases and the three benchmark cases each cover single-image, multi-image, and text-only questions. The benchmark runs use the Qwen3.5-27B SFT checkpoint (v4.6). Each numbered group in an action sequence contains all calls from that turn.\footnote{The figure layout follows \href{https://arxiv.org/pdf/2610.17043\#page=33}{Appendix G of \textit{Neos: Learning to Interleave Search and Visual Reasoning}}.}

\begingroup
\setlength{\intextsep}{5pt}
\newcommand{\SearchCasePanel}[4]{%
    \begin{figure}[!ht]
        \centering
        \includegraphics[width=\linewidth,keepaspectratio,#1]{img/cases/#2.pdf}%
        \caption{#4}\label{fig:case-#3}
    \end{figure}%
}
\newcommand{\SearchCaseFigure}[3][.92\textheight]{%
    \SearchCasePanel{height=#1}{#2}{#2}{#3}}
\newcommand{\SearchCasePart}[3]{%
    \SearchCasePanel{height=.92\textheight,page=#2}{#1}{#1_part#2}{#3}}

\SearchCaseFigure[.81\textheight]{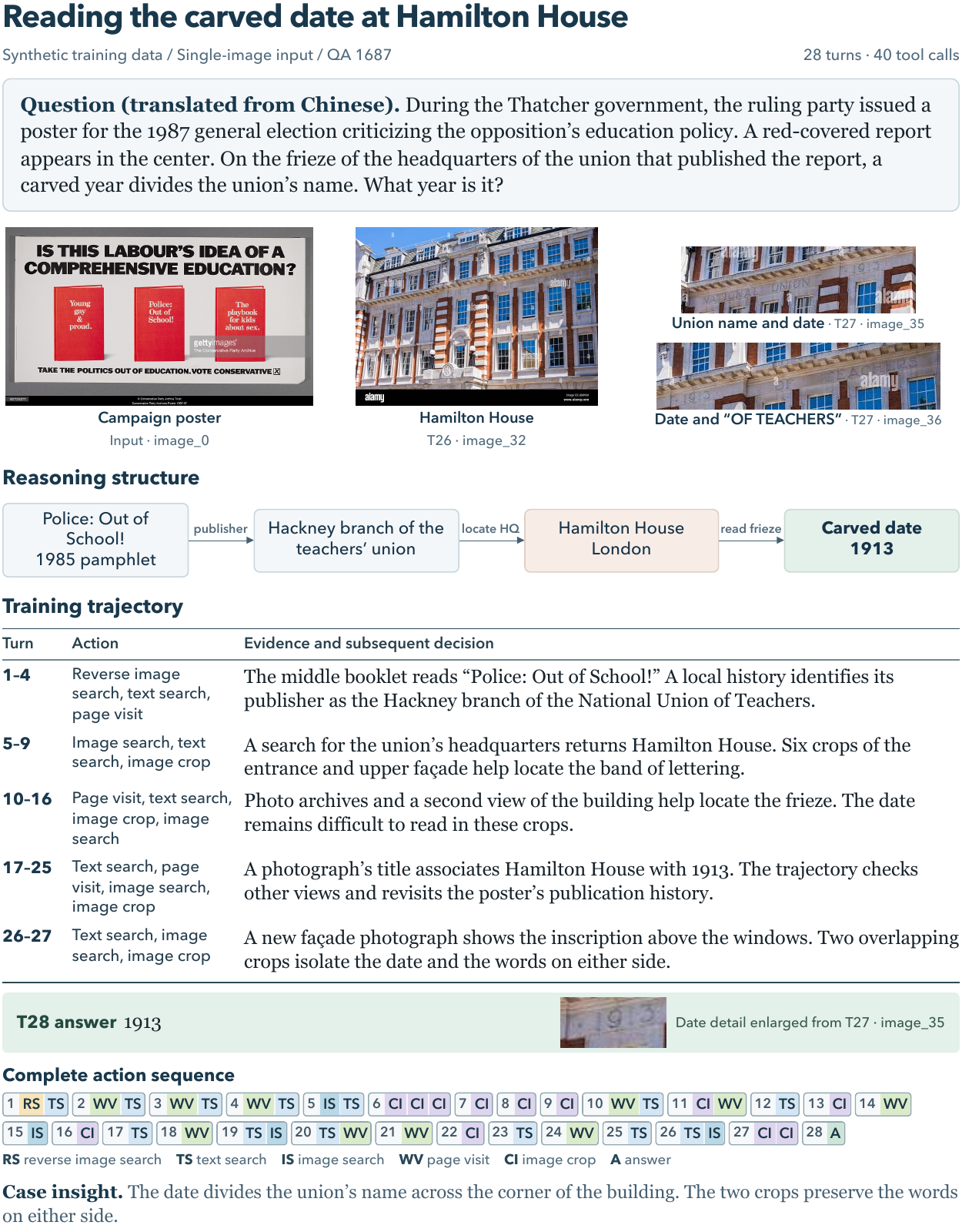}{A pamphlet on a 1987 election poster leads to an inscription on the teachers' union headquarters.}

\clearpage
\SearchCaseFigure{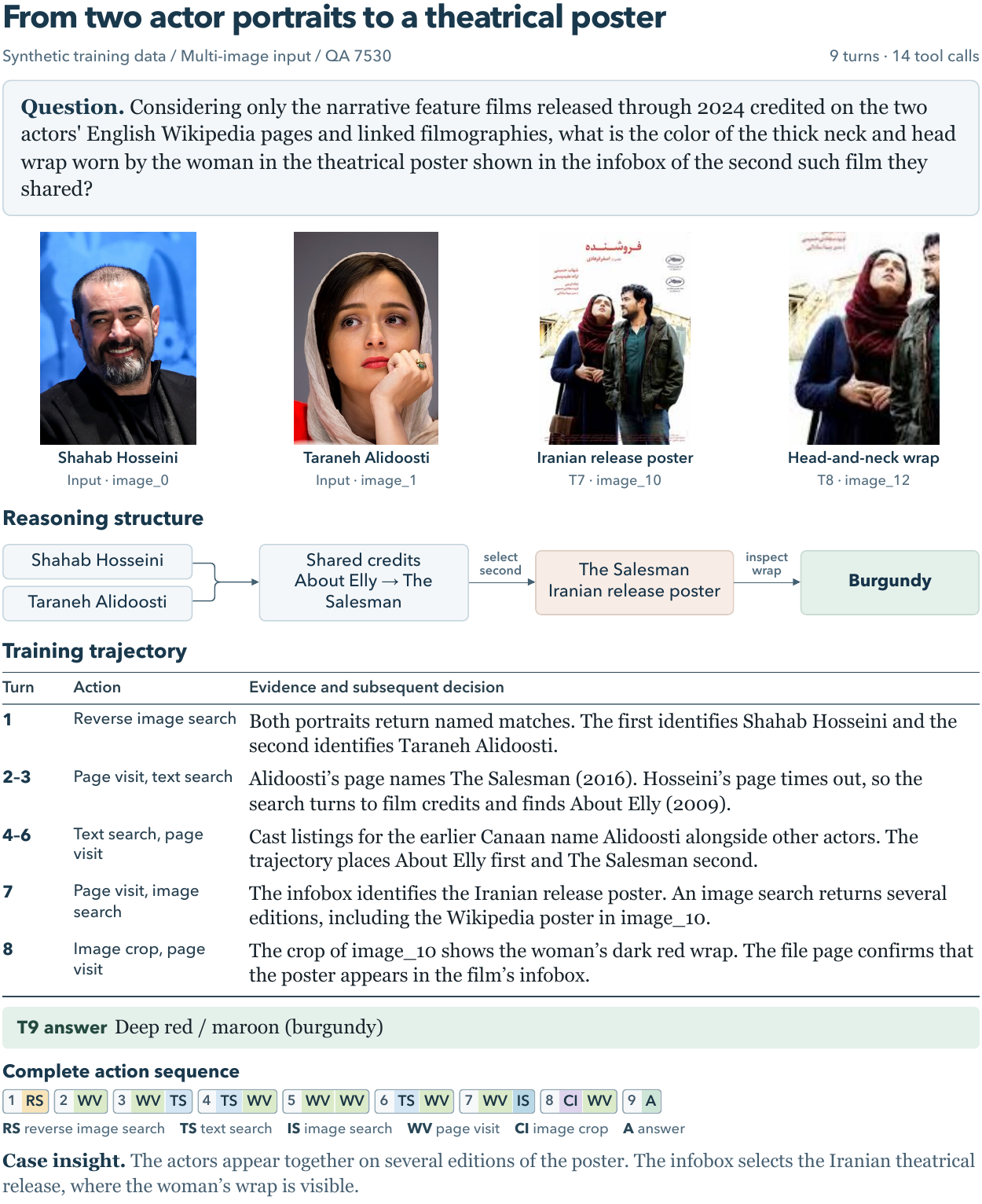}{Two actor portraits lead to the Iranian release poster for \textit{The Salesman}.}

\clearpage
\SearchCasePart{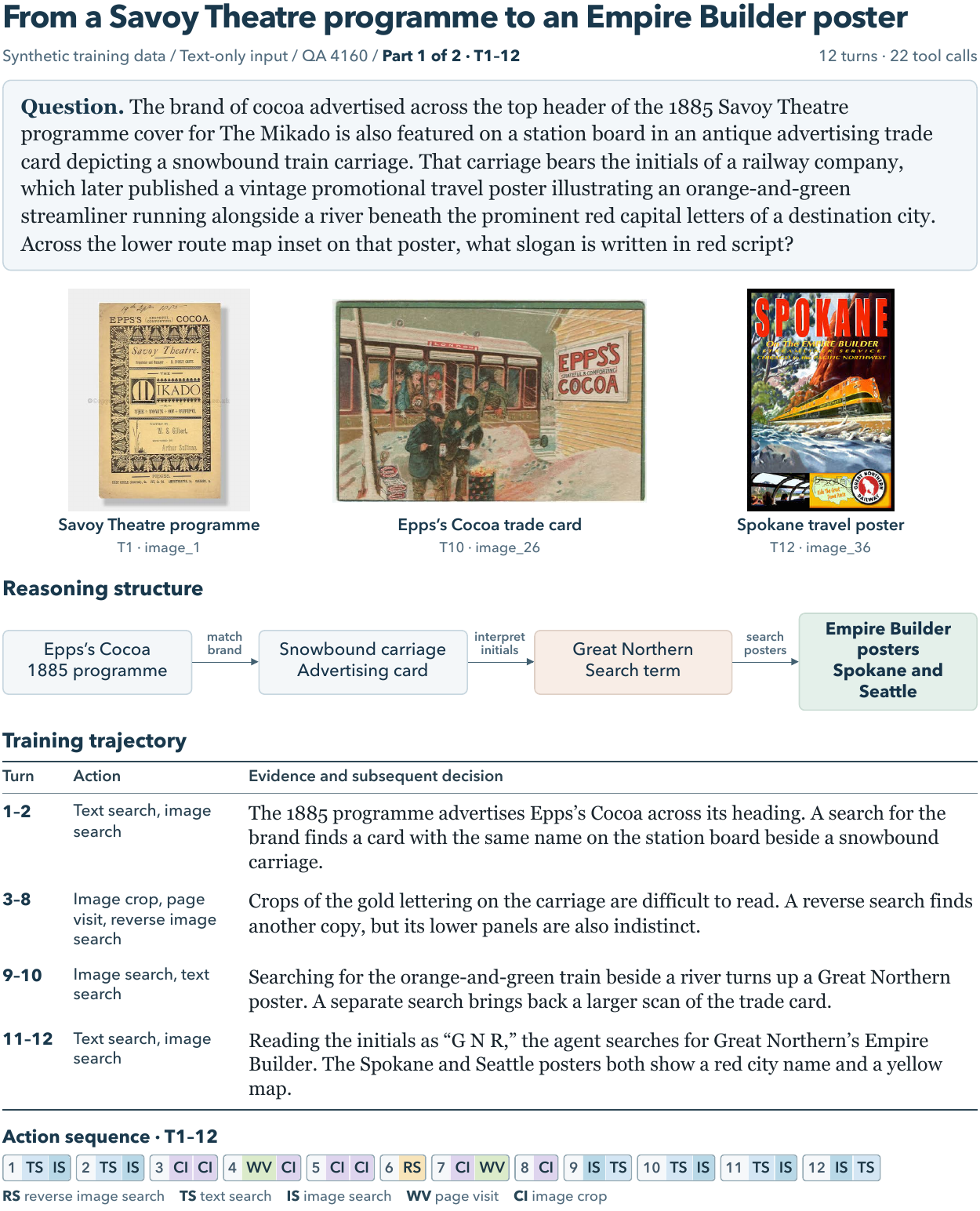}{1}{Railway poster, part 1 of 2. A cocoa advertisement on a Savoy Theatre programme leads to a trade card and a search for \textit{Empire Builder} destination posters.}

\clearpage
\SearchCasePart{synth_noimg}{2}{Railway poster, part 2 of 2. The destination poster and a 1955 advertisement use different opening verbs in otherwise similar slogans.}

\clearpage
\SearchCaseFigure{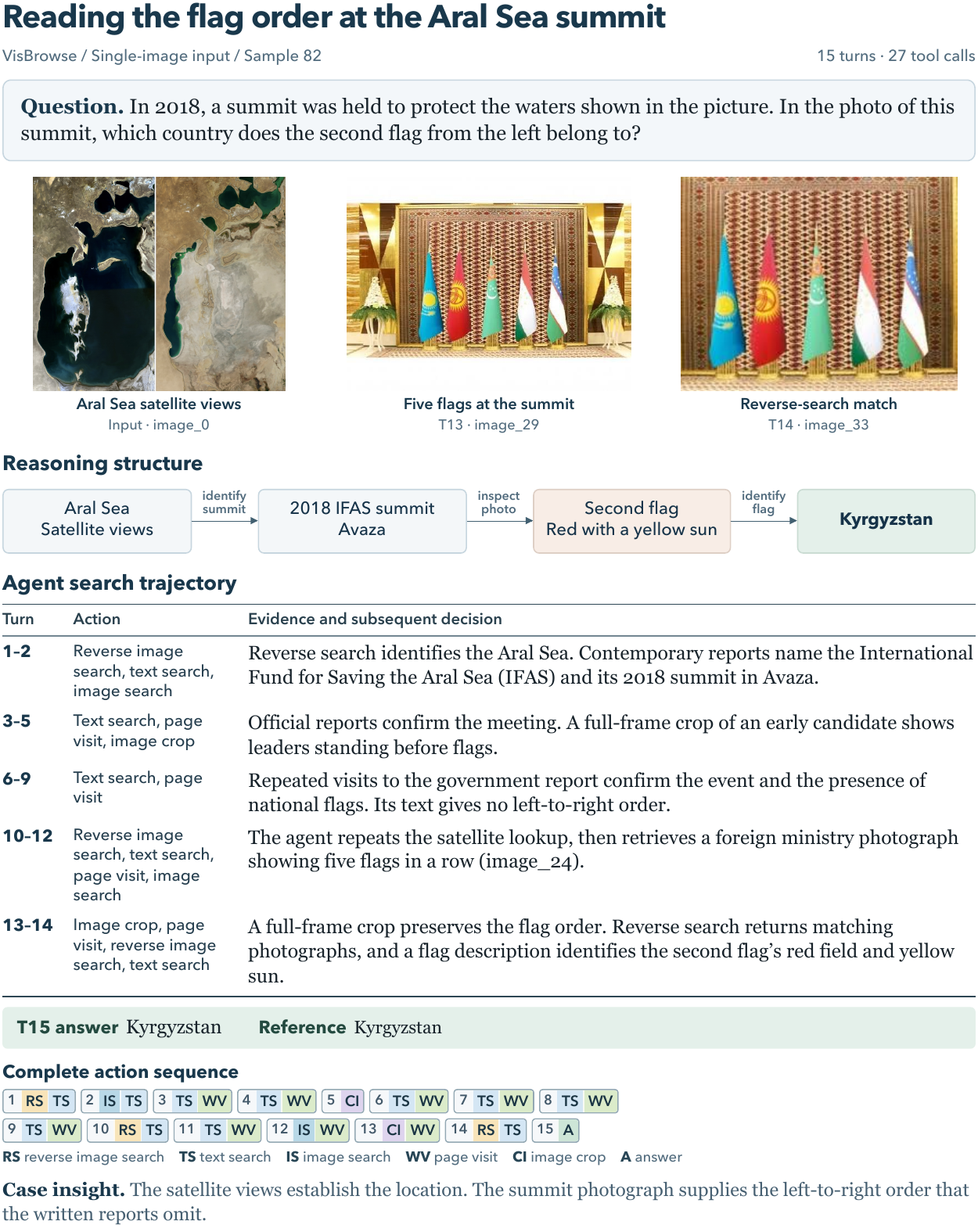}{A satellite image of the Aral Sea leads to a summit photograph in which the flags can be read in order.}

\clearpage
\SearchCaseFigure{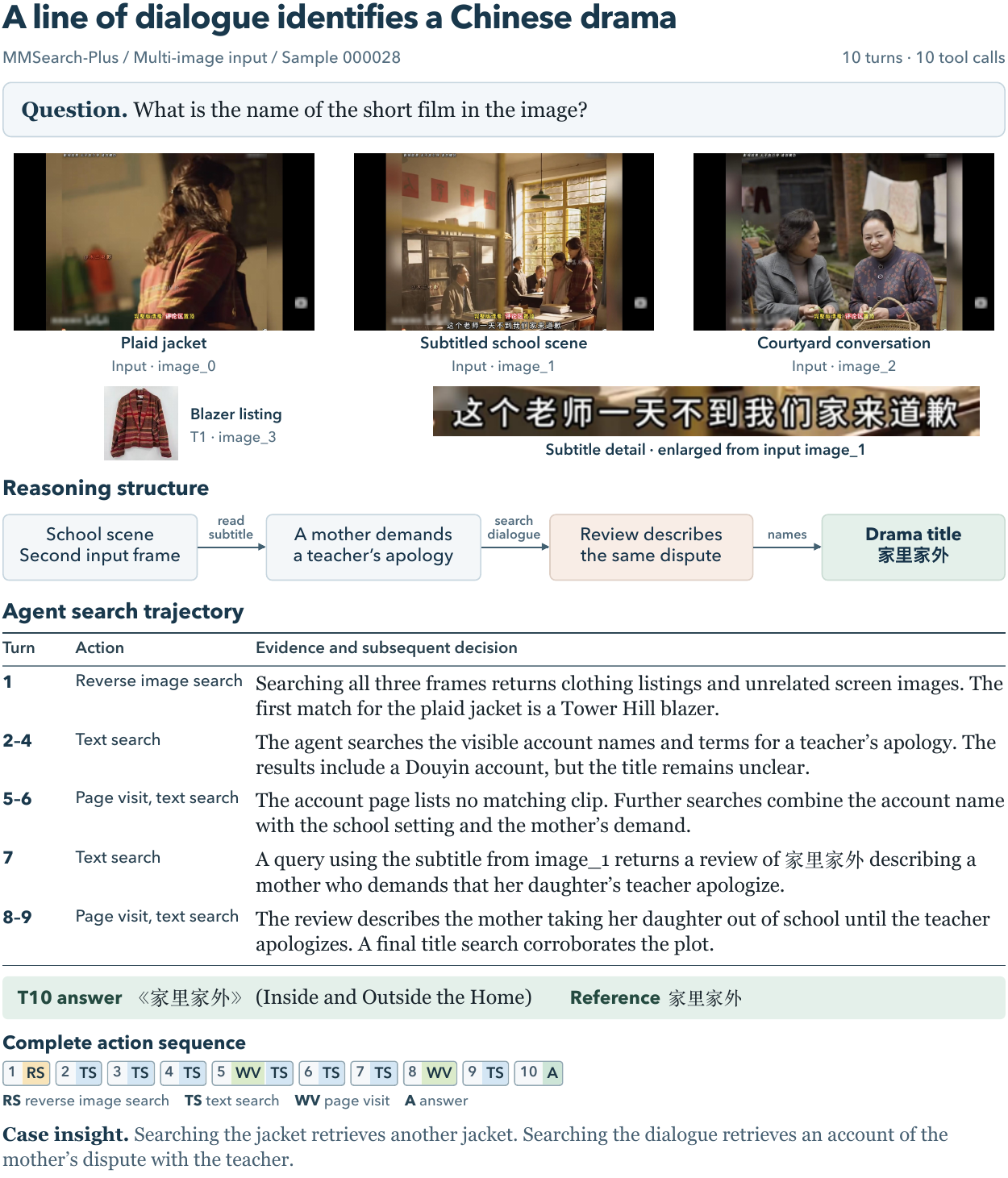}{A subtitle in the second frame links a school scene to a published review of the drama.}

\clearpage
\SearchCasePart{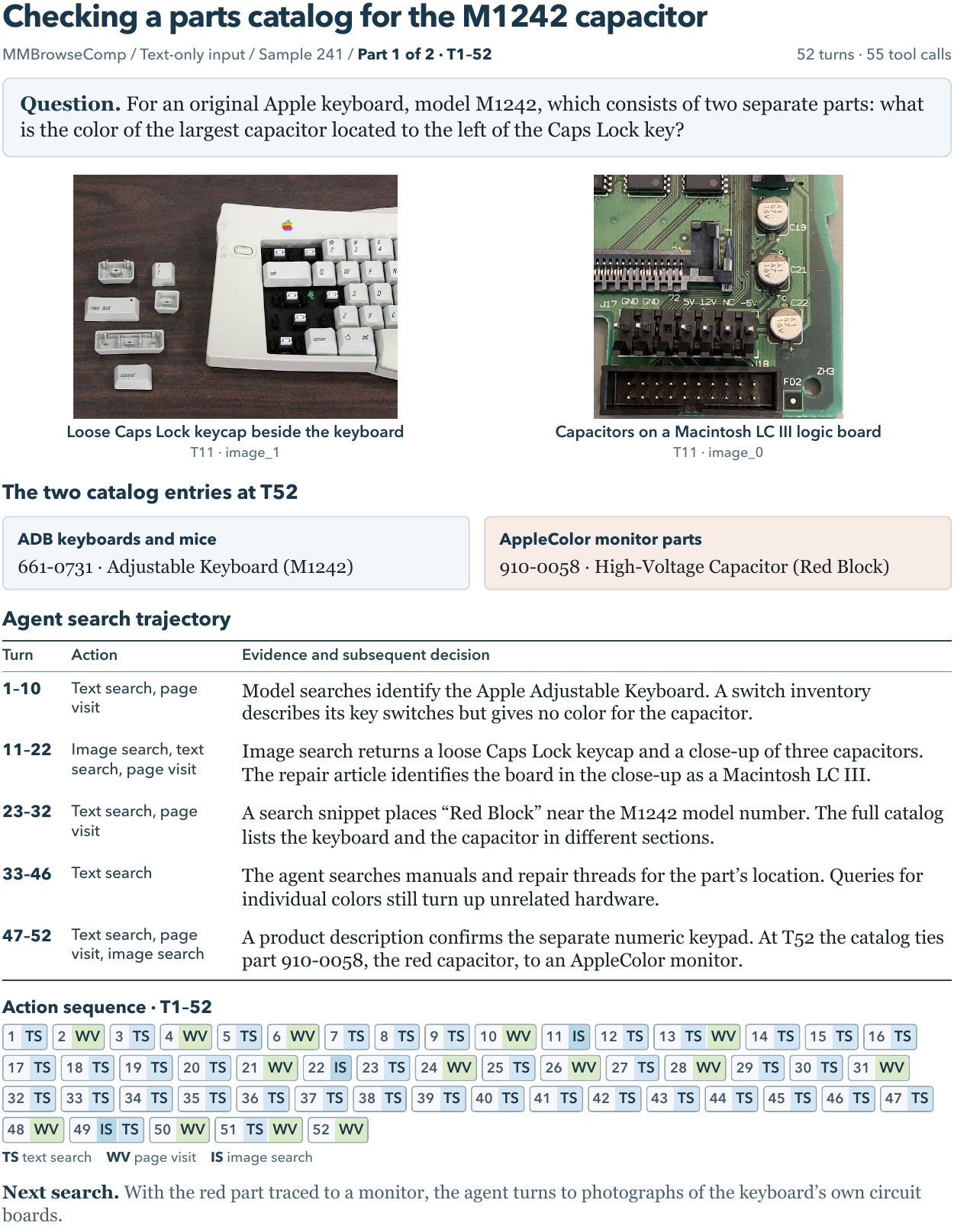}{1}{MMBrowseComp 241, part 1 of 2. The agent traces a red capacitor to a monitor and turns to photographs of the M1242 keyboard.}

\clearpage
\SearchCasePart{bench_noimg}{2}{MMBrowseComp 241, part 2 of 2. The keyboard photographs leave the capacitor beside Caps Lock unlocated. The inferred color matches the benchmark answer.}
\endgroup

\end{document}